%% file: main.tex
\documentclass[11pt]{article}

\usepackage[preprint]{acl}

\usepackage{times}
\usepackage{latexsym}

\usepackage[T1]{fontenc}

\usepackage[utf8]{inputenc}

\usepackage{microtype}

\usepackage{inconsolata}

\usepackage{graphicx}
\usepackage{amsmath}
\usepackage{enumitem}

\title{Grounded Entity--Attribute--Value Extraction from Operational Documents}

\author{
 \textbf{Yasmin Salehi\textsuperscript{1}}\thanks{Work done during an internship at Amazon.},
 \textbf{Neda Kordjazi\textsuperscript{2}}\thanks{Corresponding author.},
 \textbf{Mariam Dundua\textsuperscript{2}},
 \textbf{Vishaal Kapoor\textsuperscript{2}} \\
 \textbf{Evren Yortucboylu\textsuperscript{2}},
 \textbf{Sarthak Ahuja\textsuperscript{2}},
 \textbf{Rebecca Steinert\textsuperscript{2}} \\
 {\normalfont \textsuperscript{1}McGill University \quad \textsuperscript{2}Amazon} \\
 {\small\normalfont\texttt{\href{mailto:yasmin.salehi@mail.mcgill.ca}{yasmin.salehi@mail.mcgill.ca}}} \\
 {\small\normalfont\texttt{\{\href{mailto:nedakord@amazon.com}{nedakord},\href{mailto:madundua@amazon.com}{madundua},\href{mailto:vishaalk@amazon.com}{vishaalk},\href{mailto:yortuc@amazon.com}{yortuc},\href{mailto:sarahuja@amazon.com}{sarahuja}\}@amazon.com\quad\href{mailto:rsteinrt@amazon.de}{rsteinrt@amazon.de}}}
}


\begin{document}
\maketitle

\begin{abstract}
\input{paper/abstract}
\end{abstract}

\input{paper/introduction}

\input{paper/methodology}

\input{paper/experimental_settings}

\input{paper/results}

\input{paper/conclusion}

\bibliography{custom}

\appendix

\input{paper/appendix_new}

\end{document}

%% file: paper/abstract.tex
Extracting reusable entity--attribute--value (EAV) records from operational documents requires locating the relevant text, associating the fields correctly, and avoiding extraction from passages that make no claim. We evaluate an encoder-based pipeline with a fine-tuned span highlighter, four grouping methods, and an optional classifier for rejecting nonclaim passages, on human-annotated technical documentation for a commercial cloud computing service. Across five paired seeds, the precision-constrained configuration with the highest validation F1 reaches $71.02 \pm 3.93\%$ precision, $58.68 \pm 1.83\%$ recall, and $64.19 \pm 1.46$ exact-EAV F1 on a test set containing claims and nonclaims. A policy-guided zero-shot LLM baseline reaches 57.14 exact-EAV F1 on the same test set. Rejecting passages classified as nonclaims increases mean test precision at the cost of recall. Diagnostic experiments that supply gold entity, attribute, and value spans improve mean F1 for three grouping methods but lower it for the fourth when model weights and decision rules remain fixed.

%% file: paper/introduction.tex
\section{Introduction}
\label{sec:introduction}

Operational documents record claims about systems, resources, and
configurations. We define claims as independently interpretable factual
assertions, without any guarantee of their accuracy or current validity. In
a documentation ingestion workflow, recovering these assertions as
structured records lets downstream systems flag contradictory statements
across documents, check new or edited text against previously extracted
facts, populate knowledge bases, and answer property questions with a cited
source. Retained source spans let systems and reviewers trace each record
back to the passage that produced it.

In this work, we study \emph{explicit entity--attribute--value (EAV)
extraction}, a form of claim extraction suited to property assertions in
operational documents. Each field is a contiguous source span, and exact
offsets identify its supporting occurrence. This provides a reusable
information-extraction layer, to which downstream applications may add
modality, polarity, time, or conditions as separate fields.
Extracting those additional fields, normalizing values, and resolving
entities across passages are outside this study. Values nevertheless retain
explicit negation and qualifiers present in the annotated span.

Consider \emph{The cache timeout is 30 seconds; the worker timeout is
5 minutes}. Finding every field is insufficient if the worker's value is
assigned to the cache. Repeated property names, shared fields, and nearby
context complicate grouping. Navigation, instructions, and cross-references
can reuse the same vocabulary without asserting a complete explicit
property claim. Reliable extraction therefore requires three things at
once: grounded role spans, correct associations, and abstention on passages
that make no claim, which we call nonclaims. An incorrect association or an
extraction from a nonclaim can trigger false conflicts or consume review
effort. Precision is consequently a practical requirement, while recall
determines how much useful information is recovered.

Prompted large language models (LLMs) offer flexible extraction
\citep{xu2026zoes}, but direct per-document extraction with large models
can be costly at corpus scale \citep{arora2023evaporate}. For recurring
documentation processing, our encoder-based pipeline instead returns
source-grounded records with exact offsets, explicit abstention, and
validation-selected operating points, without a hosted generative-model
request per passage. Our evaluation focuses on extraction quality, using
off-the-shelf extractors and zero-shot LLM baselines.

Our pipeline separates span proposal, record grouping, and optional
passage-level filtering (Figure~\ref{fig:claim-pipeline}). For each seed, a
fine-tuned GLiNER2.5-base highlighter
\citep{zaratiana2024gliner,zaratiana2025gliner2,fastino2026gliner25}
proposes entity, attribute, and value spans. It supplies these candidates
and their frozen representations to four grouping heads, which assemble
candidates into records: Dense (biaffine), Strict SpERT
\citep{eberts2020spert}, direct-triplet MLP, and a candidate-pointer set prediction network (SPN)
\citep{sui2024spn}. Because all heads share the same frozen candidates, they
can be compared directly and tested with gold spans in place of predicted
ones. Each head can emit an empty set. An optional ModernBERT
claim gate \citep{warner2025modernbert} then removes the outputs of
passages it classifies as nonclaims. Our contributions are:
\begin{itemize}[leftmargin=*,topsep=2pt,itemsep=1pt,parsep=0pt]
    \item We evaluate a grounded EAV pipeline for operational documents,
    representing fields as contiguous source spans and allowing abstention,
    on 2,194 human-annotated passages, including 1,016 nonclaims.
    \item Across five paired seeds, we compare four grouping heads using
    shared frozen highlighters within each seed, evaluating each head with
    predicted and, as a diagnostic, gold candidates.
    \item We characterize precision--recall tradeoffs: in the main
    experiments, which maximize validation recall at a fixed precision
    floor, Dense leads in mean test F1 and Strict SpERT in mean test
    precision within matched training and gate conditions. The fixed claim gate raises mean test precision in all eight
    head--supervision configurations at a recall cost.
\end{itemize}

The central finding is that the candidate pool bounds exact-record
recall but does not determine achieved performance. Grouping heads respond
differently to predicted and gold candidate pools, and gold-span results
can change their ranking, so heads should be compared on predicted
candidates.

\section{Related Work}
\label{sec:related-work}

\paragraph{EAV and attribute extraction.}

SOAE extracts textual attribute--value pairs from Chinese functional
descriptions, conditioned on a supplied subject
\citep{zhang2021soae}. ZOES discovers entity structures with zero-shot LLMs
\citep{xu2026zoes}. MiliGNER generates EAV triplets for domain-specific
question answering and learns empty outputs from negative examples
\citep{zhang2026miligner}. Product extraction includes tagging
\citep{zheng2018opentag}, attribute-conditioned reading \citep{xu2019scaling},
multiple sources \citep{yang2022mave}, graph-based prediction
\citep{potta2024attrisage}, open attribute mining \citep{zhang2022oamine},
and LLM prompting \citep{brinkmann2024extractgpt}. MeasEval links measurements to entities and
properties \citep{harper2021measeval}. Our study examines explicit EAV
extraction with exact source spans, without a supplied entity or target
attribute, and compares grouping heads over shared frozen candidates.

\paragraph{Open and relational extraction.}
OpenIE extracts textual relations without a fixed relation inventory
\citep{angeli2015openie,stanovsky2018supervised,kolluru2020openie6}.
ReNoun targets nominal attributes \citep{yahya2014renoun}. SpERT, PURE, and PL-Marker study span
representations and entity-pair classification
\citep{eberts2020spert,zhong2021pure,ye2022plmarker}. CasRel and TPLinker
address overlapping triples through cascade tagging and token-pair linking
\citep{wei2020casrel,wang2020tplinker}, and HyperRED adds qualifiers to
relational facts \citep{chia2022hyperred}. We instead focus on explicit
property assertions and score whether each complete EAV record is exactly
correct.

\paragraph{Unified extraction and set prediction.}
REBEL generates triples \citep{huguetcabot2021rebel}, UIE unifies extraction
through schema-guided generation \citep{lu2022uie}, and Text-to-Table
generates tables from text \citep{wu2022texttotable}. UniEX jointly detects,
classifies, and associates spans \citep{ping2023uniex}. GLiNER supports
open-type span extraction and GLiNER2 structured outputs
\citep{zaratiana2024gliner,zaratiana2025gliner2}. GLiNER-Relex and GLiREL
extract relations for labels supplied at inference
\citep{stepanov2026glinerrelex,boylan2025glirel}. Our attribute is instead
an extracted source span, and our Strict SpERT head is the closest pairwise
alternative.
Biaffine scoring \citep{dozat2017biaffine} and SpERT motivate our linking
heads. SPN uses set matching for relational triples \citep{sui2024spn}, and
DetIE applies bipartite matching to OpenIE token masks
\citep{vasilkovsky2022detie}. We adapt these ideas to candidate-indexed EAV
records. For passage screening, ClaimBuster detects check-worthy claims
\citep{hassan2017claimbuster}, Claimify extracts claims with LLMs
\citep{metropolitansky2025claimify}, and ModernBERT has been evaluated for
sentence-level claim detection \citep{bell2025less}. Our optional gate
screens passages for explicit EAV claims.

%% file: paper/methodology.tex
\begin{figure*}[t]
    \centering
    \includegraphics[width=0.9\textwidth]{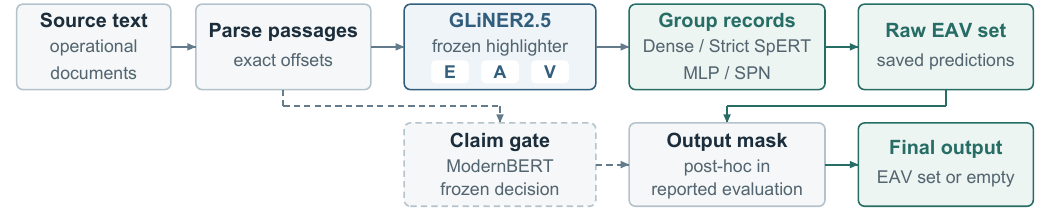}
\caption{Pipeline overview. A frozen, seed-matched GLiNER highlighter supplies candidates to a grouping head. The optional claim gate masks outputs without changing extraction checkpoints or thresholds.}
    \label{fig:claim-pipeline}
\end{figure*}

\section{Methodology}
\label{sec:methodology}

\subsection{Task definition and annotation scope}

For an input passage $x$, the system predicts an unordered, possibly empty
set of EAV records $Y(x)=\{(e_k,a_k,v_k)\}_{k=1}^{K}$, where $e_k$, $a_k$,
and $v_k$ are the entity, attribute, and value of record $k$, and $K=0$
denotes an empty output. Each field is a contiguous, verbatim span
identified by its character boundaries in $x$. An exact record is correct
only when all three roles, their character boundaries, and their
association match one gold EAV. Records may share
fields. Entity and attribute spans may overlap, but a value must be
disjoint from both.

Human annotators label every passage as a claim passage or a nonclaim,
which has no gold EAV record, and mark explicit assertions of the form \emph{entity's attribute equals
value}. No role is inferred. A deterministic parser supplies passage text,
structural metadata, and offsets. Appendix~\ref{sec:corpus-construction}
details the annotation policy.

\subsection{Frozen GLiNER role-span highlighter}
\label{sec:gliner-base}

GLiNER2.5-base (GLiNER) receives the passage and the role descriptions
\emph{claim entity}, \emph{explicit attribute}, and \emph{claim value}.
For each seed, we fine-tune exact span extraction and then freeze the
checkpoint. The corresponding grouping runs use its role-specific
candidates, confidence scores, and contextual span representations, and
gradients update only the grouping head. Repeated surface strings at
different offsets remain distinct.

Standalone highlighter evaluation uses a validation-selected threshold for
each seed. Grouping instead uses a broader pool: predictions with
confidence at least 0.05 are deduplicated and capped at the top 16 per role.
Section~\ref{sec:results} therefore reports standalone span F1 and
candidate availability (whether all three gold spans of a record enter the
pool) separately, and Appendix~\ref{sec:extended-candidates}
gives the full candidate protocol.

\subsection{Four grouping heads}
\label{sec:grouping-heads}

All heads map the three role pools to scored complete records and can emit
the empty set. They cover four association designs: pairwise links with
triplet scoring (Dense), pairwise links only (Strict SpERT), direct triplet
scoring (MLP), and set prediction (SPN). Their losses differ because their
prediction objects differ. Dense, Strict SpERT, and MLP share a
hard-negative binary cross-entropy (BCE) objective $\mathcal{L}^{\rho}_{T}$
for prediction type $T$, which is either a role pair or the complete
triplet. It averages BCE over the positive items of type $T$ and, with
equal weight, over the $\rho$ highest-loss negatives per positive. Selecting high-loss negatives focuses
training on difficult incorrect associations. Appendix~\ref{sec:extended-heads}
gives the full definition.

\paragraph{Dense.}
Three directional biaffine modules score entity--attribute (EA),
entity--value (EV), and attribute--value (AV) links. A low-rank trilinear
module and an MLP over link and triplet features score complete records:
\[
\mathcal{L}_{\mathrm{Dense}}=
0.25\,\operatorname{mean}
\{\mathcal{L}_{EA}^{12},\mathcal{L}_{EV}^{12},
\mathcal{L}_{AV}^{12}\}
+\mathcal{L}_{EAV}^{24}.
\]
Superscripts denote hard-negative ratios, and the mean includes only active
pair types. Decoder policies are selected on validation
(Appendix~\ref{sec:extended-heads}).

\paragraph{Strict SpERT.}
Our SpERT adaptation \citep{eberts2020spert} scores the same three
role-pair types with nonlinear classifiers and has no complete-triplet
classifier. Its loss is
$\mathcal{L}_{\mathrm{SpERT}}=\operatorname{mean}\{\mathcal{L}_{EA}^{12},\mathcal{L}_{EV}^{12},\mathcal{L}_{AV}^{12}\}$.
A triplet's score is the minimum of its three link probabilities, and all
three must pass the selected threshold. No uniqueness constraint is imposed.

\paragraph{MLP.}
The direct-triplet MLP scores the Cartesian product of the entity, attribute, and
value pools, $E\times A\times V$, using candidate representations, local
context, positions, and confidences. Its loss is
$\mathcal{L}_{\mathrm{MLP}}=\mathcal{L}_{EAV}^{24}$. Every complete combination above the selected threshold is retained.

\paragraph{SPN.}
In the candidate-pointer SPN, ten learned queries attend to memory constructed from frozen candidate and
passage representations. Each predicts record presence and one candidate pointer per role. For query $q$
and gold record $k$, the matching cost is
\[
\begin{aligned}
C(q,k)={}&-\log p_q(\mathrm{present})\\
&-\textstyle\sum_{r}\log p_q(g_{k,r}\mid r),
\end{aligned}
\]
where $g_{k,r}$ is the candidate index for role $r\in\{E,A,V\}$ of gold
record $k$.
A one-to-one minimum-cost assignment matches gold records to queries.
Matched pointers receive cross-entropy. Presence receives BCE, with weight
0.1 for unmatched active queries' no-object targets. The total loss is
$\mathcal{L}_{\mathrm{SPN}}=\mathcal{L}_{\mathrm{pointer}}+\mathcal{L}_{\mathrm{presence}}$. Thresholding and deduplication yield at most
ten records. This adapts set prediction \citep{sui2024spn} to
candidate-indexed EAVs. Scoring details appear in
Appendix~\ref{sec:extended-heads}.

\subsection{Training regimes and claim gate}
\label{sec:training-diagnostic}

For each role $r$, let $P_r$ and $G_r$ be the predicted and gold span pools.
\emph{Gold-plus-predicted} training uses $P_r\cup G_r$, deduplicated by
role and offsets. Missing gold spans receive frozen GLiNER representations
and explicit-span probabilities before the head observes them.
\emph{Predicted-only} training uses $P_r$, so unreachable gold records cannot
supply positive complete-candidate targets. Both regimes retain false
candidates. Ordinary validation and test inference always use $P_r$.

Claim-only training contains claim passages and their negative candidate
combinations. Mixed training adds real nonclaims with empty-set targets.
Masking and supervision details appear in Appendix~\ref{sec:extended-candidates}.

A ModernBERT-base claim gate, trained on human claim labels for real
passages, uses passage text and structural indicators. It is fixed after
validation selection and shared across all heads and seeds. It supplies no grouping features: rejected
passages have their already-computed outputs replaced by the empty set.
This evaluates filtering accuracy, not compute savings from routing.

%% file: paper/experimental_settings.tex
\section{Experimental Setup}
\label{sec:experiments}

\paragraph{Corpus and splits.}

The corpus consists of human-annotated passages from the technical
documentation of a commercial cloud computing service. It contains 1,178
claim passages with 1,728 EAV
records and 1,016 nonclaims (Table~\ref{tab:corpus-composition}). Training
includes 634 real claim passages and 314 synthetic rewrites, which turn
implicit-attribute claims into explicit training examples
(Appendix~\ref{sec:corpus-construction}). Validation and test use only real-source
passages, and their claim passages and nonclaims together form the
\emph{mixed stream} used for evaluation. Source documents, extracted regions, and model inputs are
pairwise disjoint across splits. The test split was annotated model-blind and subsequently
human-audited for annotation and boundary consistency.

\paragraph{Training and selection.}
Within each seed, all head configurations share one frozen highlighter
(Section~\ref{sec:gliner-base}), enabling matched comparisons. Across five
seeds, each head is trained under two
candidate-supervision regimes (gold-plus-predicted or predicted-only), two
training populations (claim-only or mixed), and two selection objectives, yielding 160 training runs. Each run selects its checkpoint,
threshold, and any decoder policy on validation claim passages. The primary
recall-at-precision (R@P) objective maximizes validation exact-EAV recall
subject to a precision floor of 77.78\%, the validation precision of an
earlier pairwise grouping prototype (98 correct records among 126
predictions). All
80 R@P runs met this floor, and the other 80 runs maximize validation F1
(Appendix~\ref{sec:extended-selection}).

\paragraph{Metrics.}
We report micro precision, recall, and F1 for exact complete EAV records.
Each seed is scored separately, and summaries report the arithmetic mean
and sample standard deviation (SD). Same-role containment relaxes boundaries for diagnosis only but
keeps role and association requirements.

\paragraph{Baselines.}
We assess off-the-shelf EAV extraction without task-specific fine-tuning
using GLiNER2.5 (native 0.50 or validation-calibrated thresholds),
NuExtract 2.0 2B \citep{numind2025nuextract}, and one commercial frontier LLM with generic or
policy-guided prompts. Policy guidance supplies the human annotators'
annotation and audit rules. Neither prompt uses labeled
demonstrations, and prompts and schema are frozen before test
(Appendix~\ref{sec:baseline-protocol}).

%% file: paper/results.tex
\section{Results}
\label{sec:results}

We report mixed-trained heads under R@P selection. The 77.78\% floor
applies to validation claim passages and does not guarantee the same
precision on the mixed stream or on test.

\subsection{Mixed-stream extraction}

\begin{table*}[!t]
\centering
\footnotesize
\setlength{\tabcolsep}{3pt}
\renewcommand{\arraystretch}{0.95}
\begin{tabular*}{\textwidth}{@{\extracolsep{\fill}}llrrrrrr@{}}
\hline
& & \multicolumn{3}{c}{Validation} & \multicolumn{3}{c}{Test} \\
\cline{3-5}\cline{6-8}
Grouping head & Gate & P & R & F1 & P & R & F1 \\
\hline
\multicolumn{8}{l}{\textit{Gold-plus-predicted supervision}} \\
\hline
Dense & Off & $74.43\pm1.16$ & $67.18\pm2.15$ & $70.61\pm1.60$ & $66.19\pm3.24$ & $60.66\pm1.83$ & $63.25\pm1.62$ \\
Dense$^\dagger$ & On & $76.83\pm0.15$ & $67.18\pm2.15$ & $71.67\pm1.25$ & $71.02\pm3.93$ & $58.68\pm1.83$ & $64.19\pm1.46$ \\
Strict SpERT & Off & $76.73\pm0.74$ & $54.23\pm10.85$ & $63.06\pm7.70$ & $73.96\pm1.86$ & $47.50\pm5.31$ & $57.67\pm3.62$ \\
Strict SpERT & On & $77.33\pm0.46$ & $54.23\pm10.85$ & $63.25\pm7.68$ & $77.00\pm1.16$ & $45.66\pm5.21$ & $57.17\pm3.98$ \\
MLP & Off & $76.63\pm0.55$ & $48.33\pm3.67$ & $59.21\pm2.77$ & $72.61\pm4.53$ & $46.32\pm2.35$ & $56.45\pm1.44$ \\
MLP & On & $77.62\pm0.89$ & $48.33\pm3.67$ & $59.49\pm2.61$ & $76.43\pm4.83$ & $44.61\pm2.15$ & $56.21\pm0.83$ \\
SPN & Off & $74.09\pm1.90$ & $63.85\pm4.50$ & $68.54\pm3.12$ & $64.65\pm1.34$ & $56.32\pm3.37$ & $60.16\pm2.21$ \\
SPN & On & $76.50\pm0.37$ & $63.85\pm4.50$ & $69.53\pm2.72$ & $68.61\pm1.33$ & $54.34\pm3.37$ & $60.60\pm2.28$ \\
\hline
\multicolumn{8}{l}{\textit{Predicted-only supervision}} \\
\hline
Dense & Off & $74.59\pm0.59$ & $65.90\pm1.78$ & $69.97\pm1.21$ & $65.71\pm2.03$ & $61.45\pm1.10$ & $63.50\pm1.46$ \\
Dense & On & $76.95\pm0.16$ & $65.90\pm1.78$ & $70.98\pm1.04$ & $73.10\pm3.04$ & $59.47\pm1.10$ & $65.57\pm1.70$ \\
Strict SpERT & Off & $76.45\pm0.95$ & $62.05\pm2.10$ & $68.49\pm1.62$ & $75.35\pm5.08$ & $52.76\pm1.70$ & $62.01\pm2.36$ \\
Strict SpERT & On & $77.18\pm0.67$ & $62.05\pm2.10$ & $68.78\pm1.53$ & $77.55\pm4.54$ & $50.79\pm1.70$ & $61.34\pm2.17$ \\
MLP & Off & $76.34\pm0.73$ & $48.33\pm2.70$ & $59.15\pm1.85$ & $73.29\pm0.74$ & $47.63\pm2.01$ & $57.72\pm1.48$ \\
MLP & On & $76.95\pm0.49$ & $48.33\pm2.70$ & $59.33\pm1.94$ & $77.27\pm1.29$ & $45.66\pm2.01$ & $57.39\pm1.83$ \\
SPN & Off & $75.30\pm2.14$ & $61.03\pm4.50$ & $67.36\pm3.26$ & $65.23\pm3.34$ & $53.95\pm3.63$ & $59.01\pm3.03$ \\
SPN & On & $76.54\pm0.43$ & $61.03\pm4.50$ & $67.83\pm2.71$ & $68.02\pm2.79$ & $51.97\pm3.63$ & $58.87\pm2.86$ \\
\hline
\end{tabular*}

\caption{Mixed-stream exact-EAV results (\%; mean $\pm$ SD, five paired seeds) for mixed-trained R@P heads with predicted candidates. The $P\geq77.78\%$ floor applies to validation claim passages only. $^\dagger$Highest validation F1.}
\label{tab:base-main}
\end{table*}

Among these runs, the configuration with the highest mean validation F1, Dense with
gold-plus-predicted supervision and the gate on, reaches $71.02\pm3.93$\%
test precision, $58.68\pm1.83$\% recall, and $64.19\pm1.46$ F1
(Table~\ref{tab:base-main}). Under the same supervision and gate condition,
Strict SpERT has higher precision ($77.00\pm1.16$\%) but lower recall
($45.66\pm5.21$\%) and F1 ($57.17\pm3.98$). Dense leads mean test F1 in
all four supervision and gate settings. Its highest test F1
($65.57\pm1.70$, predicted-only supervision with the gate on) comes from a
configuration that validation did not select. Exploratory paired tests (Holm-adjusted)
under predicted-only R@P with gate off find higher Dense recall and F1 but
lower precision than MLP, and higher recall than Strict SpERT
(Appendix~\ref{sec:significance-tests}).

Supervision effects depend on head and split. On test, predicted-only
training raises mean F1 for Dense, Strict SpERT, and MLP, although each
gain is within one seed SD, and lowers it for SPN under both gate
conditions. On validation, Dense, SPN, and, marginally, MLP favor
gold-plus-predicted training. Strict SpERT's largest mean test gain
($+4.34\pm4.52$ points, gate off) shows substantial seed variability.

The gate increases mean test precision in all eight head and supervision
configurations while reducing recall, and its F1 effect varies by head and
supervision. The gate retains all validation claim passages, so validation recall is
unchanged. On test, it retains 113 of 115 claim passages and rejects 154 of
164 nonclaims (Table~\ref{tab:gate-results}). Gated seed variability is conditional on this single
fixed gate. Additional configurations and
paired ablations appear
in Appendices~\ref{sec:base-factorial-results}
and~\ref{sec:base-ablations}.

\subsection{Zero-shot baselines}

\begin{table*}[!t]
\centering
\footnotesize
\setlength{\tabcolsep}{2.5pt}
\begin{tabular*}{\textwidth}{@{\extracolsep{\fill}}lrrrrrrrrrrrr@{}}
\hline
& \multicolumn{6}{c}{Validation} & \multicolumn{6}{c}{Test} \\
\cline{2-7}\cline{8-13}
& \multicolumn{3}{c}{Exact EAV} & \multicolumn{3}{c}{Containment EAV} & \multicolumn{3}{c}{Exact EAV} & \multicolumn{3}{c}{Containment EAV} \\
\cline{2-4}\cline{5-7}\cline{8-10}\cline{11-13}
Baseline & P & R & F1 & P & R & F1 & P & R & F1 & P & R & F1 \\
\hline
GLiNER2.5, native threshold & 8.47 & 3.21 & 4.65 & 33.90 & 12.82 & 18.60 & 6.90 & 2.63 & 3.81 & 22.41 & 8.55 & 12.38 \\
GLiNER2.5, validation-calibrated & 26.32 & 3.21 & 5.71 & 63.16 & 7.69 & 13.71 & 15.38 & 2.63 & 4.49 & 42.31 & 7.24 & 12.36 \\
NuExtract 2.0 2B & 12.58 & 12.82 & 12.70 & 33.96 & 34.62 & 34.29 & 13.64 & 15.79 & 14.63 & 23.86 & 27.63 & 25.61 \\
LLM, generic prompt & 21.39 & 25.64 & 23.32 & 37.43 & 44.87 & 40.82 & 25.00 & 28.95 & 26.83 & 43.18 & 50.00 & 46.34 \\
LLM, policy-guided prompt & 51.39 & 47.44 & 49.33 & 72.92 & 67.31 & 70.00 & 55.21 & 59.21 & 57.14 & 69.33 & 74.34 & 71.75 \\
\hline
\end{tabular*}
\caption{Zero-shot baselines on the mixed stream (\%; single runs without task fine-tuning or demonstrations).}
\label{tab:baselines-main}
\end{table*}

Annotation-policy guidance raises the LLM's test exact-EAV F1 from 26.83 to
57.14 (Table~\ref{tab:baselines-main}), with 55.21\% precision and 59.21\%
recall. Under exact matching, the validation-selected Dense configuration
leads it by 7.05 F1 points (64.19 vs 57.14, or 63.25 with the gate off)
through higher precision at similar recall, a comparison in which only our
pipeline is fine-tuned on the task. Containment, reported for the baselines
only as a boundary diagnostic, raises the LLM's test F1 to 71.75, showing
sensitivity to span boundaries. Even with containment, test F1 remains
12.38 for native GLiNER, 12.36 for calibrated GLiNER, and 25.61 for
NuExtract, so the boundary differences it forgives cannot fully explain
their low exact-match scores.

\subsection{Candidate quality and grouping}

\begin{table*}[!t]
\centering
\footnotesize
\setlength{\tabcolsep}{4pt}
\renewcommand{\arraystretch}{0.95}
\begin{tabular}{lrrrrr}
\hline
& Predicted & \multicolumn{3}{c}{Gold candidates} & Paired change \\
\cline{2-2}\cline{3-5}\cline{6-6}
Grouping head & F1 & P & R & F1 & $\Delta$F1 \\
\hline
\multicolumn{6}{l}{\textit{Validation, gold-plus-predicted supervision}} \\
\hline
Dense & $72.16\pm1.25$ & $97.06\pm1.31$ & $71.03\pm2.77$ & $81.99\pm1.58$ & $+9.83\pm1.38$ \\
Strict SpERT & $63.54\pm7.70$ & $97.27\pm2.74$ & $37.56\pm11.16$ & $53.26\pm12.16$ & $-10.28\pm5.71$ \\
MLP & $59.92\pm2.69$ & $97.99\pm1.38$ & $48.33\pm3.67$ & $64.65\pm3.13$ & $+4.73\pm0.50$ \\
SPN & $70.17\pm2.78$ & $95.53\pm1.75$ & $82.31\pm2.47$ & $88.42\pm2.04$ & $+18.25\pm2.67$ \\
\hline
\multicolumn{6}{l}{\textit{Validation, predicted-only supervision}} \\
\hline
Dense & $71.48\pm1.04$ & $96.69\pm1.91$ & $70.26\pm1.07$ & $81.37\pm0.61$ & $+9.89\pm1.38$ \\
Strict SpERT & $69.13\pm1.35$ & $93.81\pm1.44$ & $46.28\pm2.92$ & $61.93\pm2.48$ & $-7.20\pm2.60$ \\
MLP & $59.76\pm1.99$ & $97.65\pm0.65$ & $48.33\pm2.70$ & $64.63\pm2.53$ & $+4.87\pm0.56$ \\
SPN & $68.37\pm2.84$ & $93.76\pm2.87$ & $78.72\pm6.32$ & $85.41\pm3.30$ & $+17.05\pm1.97$ \\
\hline
\multicolumn{6}{l}{\textit{Test, gold-plus-predicted supervision}} \\
\hline
Dense & $65.74\pm1.38$ & $94.76\pm1.63$ & $66.45\pm2.67$ & $78.09\pm2.04$ & $+12.35\pm2.30$ \\
Strict SpERT & $58.75\pm3.93$ & $98.71\pm2.07$ & $30.79\pm10.08$ & $46.12\pm12.07$ & $-12.63\pm8.50$ \\
MLP & $57.74\pm1.05$ & $97.49\pm3.49$ & $46.45\pm2.44$ & $62.83\pm1.53$ & $+5.09\pm0.96$ \\
SPN & $62.44\pm2.14$ & $92.88\pm1.41$ & $80.39\pm2.05$ & $86.17\pm1.17$ & $+23.73\pm2.75$ \\
\hline
\multicolumn{6}{l}{\textit{Test, predicted-only supervision}} \\
\hline
Dense & $67.16\pm1.57$ & $95.85\pm0.92$ & $67.11\pm2.91$ & $78.92\pm2.21$ & $+11.76\pm2.80$ \\
Strict SpERT & $62.97\pm2.09$ & $99.01\pm0.92$ & $39.08\pm3.74$ & $55.96\pm3.75$ & $-7.01\pm5.74$ \\
MLP & $59.18\pm1.86$ & $97.07\pm1.76$ & $47.63\pm2.01$ & $63.88\pm1.90$ & $+4.70\pm0.27$ \\
SPN & $60.79\pm2.93$ & $91.64\pm1.71$ & $74.61\pm5.54$ & $82.15\pm3.43$ & $+21.35\pm1.80$ \\
\hline
\end{tabular}

\caption{Gold-candidate oracle on claim passages (\%; mean $\pm$ SD over five seeds, mixed-trained R@P heads, gate off). Gold spans replace predicted candidates, with checkpoints, thresholds, and decoders fixed. $\Delta$F1 is the paired gold-minus-predicted F1. Excluding nonclaims changes predicted F1 relative to Table~\ref{tab:base-main}.}
\label{tab:oracle-main}
\end{table*}

At its standalone threshold, the fine-tuned highlighter reaches
$85.27\pm0.66$ test exact-span F1 (Table~\ref{tab:highlighter-seeds}). The
broader grouping pool (Section~\ref{sec:gliner-base}) contains all three
exact spans for $91.05\pm1.78$\% of test EAVs
(Table~\ref{tab:candidate-reachability}), which caps exact-EAV recall, while
test recall peaks at 61.45\% (Table~\ref{tab:base-main}).

To test how heads respond to candidate quality, we run a gold-candidate
oracle on matched claim passages. It replaces predicted candidates with
gold role spans at inference while keeping each head's checkpoint,
threshold, and decoder fixed (Table~\ref{tab:oracle-main};
Appendix~\ref{sec:diagnostic-protocols}). This changes the head ranking: Dense leads
with predicted candidates, whereas SPN leads with gold candidates, on both
validation and test under both supervision regimes. SPN gains the most
on test ($+23.73$ and $+21.35$ F1 points, Table~\ref{tab:oracle-main}). Dense and MLP
also improve, while Strict SpERT loses F1 despite high precision. MLP's
recall is unchanged across all five seeds in three of the four settings, so
its F1 gains in those settings come entirely from fewer false positives.
Strict SpERT conditions pair scores on a context vector formed by
averaging candidate representations within each role and then across
roles. Replacing predicted candidates with gold spans changes this context,
which may contribute to the observed recall and F1 decline under the fixed threshold.

Because these decision rules stay fixed, gold-candidate scores are
diagnostics, not guaranteed upper bounds. The oracle changes two
things at once: it removes false candidates that compete with correct ones,
and it restores missing spans. To separate these effects for SPN with
gold-plus-predicted supervision, we remove only the false
candidates using gold information. This raises test F1 on claim passages from 62.44 to 84.59,
recovering 22.15 of the 23.73-point oracle
gain (Appendix~\ref{sec:competition-results}). This evidence is specific
to SPN.

%% file: paper/conclusion.tex
\section{Conclusion}
\label{sec:conclusion}

We presented a pipeline for grounded EAV extraction from operational
documents. Across five paired seeds, gold spans changed head rankings,
motivating evaluation on predicted candidates, and false-candidate removal
for SPN highlighted candidate competition. Under R@P, Dense led mean test
F1 and Strict SpERT led mean test precision, so head choice will depend on
the costs of incorrect and missed records. The gate raised mean test
precision in all eight configurations at a cost of about two recall points,
with mixed F1 effects. Overall, our validation-selected configuration exceeded every zero-shot
baseline in exact-EAV F1 while keeping each record traceable to its source.

\clearpage
\section*{Limitations}

\paragraph{Explicit-span scope.}
The task requires literal spans for all three roles. Assertions with an
implicit attribute, such as \emph{The instance runs Ubuntu}, require a
separate inference or rewriting component. Empty output means that no
complete explicit EAV was extracted, not that the passage contains no fact.
Exact-span evaluation does not normalize values, resolve cross-passage
entities, or establish factual truth and currency.

\paragraph{Domain and data access.}
The evidence comes from the technical documentation of one commercial
cloud computing service. Source documents, regions, and model inputs are disjoint
across splits, but generalization to other organizations, writing styles,
and domains requires new evaluation. The corpus is proprietary and will not
be publicly released. Validation and test each contain 115 claim passages
(156 and 152 EAV records) and 163 and 164 nonclaims, so one test record
equals 0.66 recall points. Seed SDs reflect training variance on fixed
splits, not sampling variance.

\paragraph{Baseline scope.}
We evaluate one commercial frontier LLM, two zero-shot prompts, and its lowest
supported reasoning setting. We do not name the commercial LLM, which limits exact
reproduction of this baseline. Few-shot prompting and broader model, latency,
throughput, end-to-end inference cost, and prompt sensitivity studies
remain future work.

\paragraph{Gate scope.}
We apply the gate post hoc to mixed-trained heads and do not evaluate
claim-only heads with the gate on the mixed stream.

%% file: paper/appendix_new.tex
\clearpage

\section{Supporting Data and Evaluation Protocol}
\label{sec:experimental-details}

\subsection{Annotation scope and corpus composition}
\label{sec:corpus-construction}

Human annotators assigned all claim/nonclaim labels and EAV span annotations
across training, validation, and test, including labels for the training
rewrites. Annotations follow \emph{entity's attribute equals value}. All three fields
are contiguous source spans. Attributes must be explicit, and values retain
negation, operators, units, and coordination needed for the assertion.
Nonsemantic leading articles are omitted. Entity and attribute may overlap,
but values are disjoint from both. Explicit EAVs are annotated exhaustively,
including those in conditions or contextual clauses, without inferring
unstated relations. Repeated strings are identified by their source offsets.

The training set includes 314 re-audited synthetic rewrites that make
implicit attributes explicit while preserving polarity and qualifiers.
Each rewrite inserts the annotated attribute name using a fixed template
(\emph{For [entity], the [attribute] is [value].}), only for affirmed,
observed, unconditioned implicit claims, and appears only in training.
Rewrites are also excluded from gate training. Nonclaims have empty-set
targets. Documents, extracted regions, and model inputs are disjoint across
splits. The test split was annotated model-blind and subsequently
human-audited for annotation and boundary consistency.
Table~\ref{tab:corpus-composition} counts passages and complete EAV records
separately: one claim passage may contain several records. Real and
synthetic claim passages sum to the claim-passage count, and nonclaims contain
no gold EAV records.
\begin{table*}[!t]
\centering
\footnotesize
\setlength{\tabcolsep}{3pt}
\renewcommand{\arraystretch}{1.12}
\begin{tabular*}{\textwidth}{@{\extracolsep{\fill}}lrrrrr@{}}
\hline
Split & \shortstack{Claim\\passages} & \shortstack{EAV\\records} & \shortstack{Real claim\\passages} & \shortstack{Synthetic\\passages} & Nonclaims \\
\hline
Train & 948 & 1,420 & 634 & 314 & 689 \\
Validation & 115 & 156 & 115 & 0 & 163 \\
Test & 115 & 152 & 115 & 0 & 164 \\
Total & 1,178 & 1,728 & 864 & 314 & 1,016 \\
\hline
\end{tabular*}

\caption{Corpus composition. Mixed evaluation includes nonclaims, and claim-only evaluation excludes them.}
\label{tab:corpus-composition}
\end{table*}

\subsection{Candidate supervision}
\label{sec:extended-candidates}
\label{sec:implementation-candidates}
Grouping uses the seed-matched frozen highlighter, a confidence floor of
0.05, and at most 16 candidates per role, deduplicated by role and exact
offsets. Gold-plus-predicted training injects missing gold spans and replaces
their temporary scores with GLiNER explicit-span probabilities before the
head receives them. In the training audit, 23--29 of 3,972 gold spans per
seed had probability stored as exactly 0.0. Their contextual representations
and gold supervision were retained. Predicted-only training injects no spans.
Both regimes retain false candidates, and ordinary evaluation is predicted-only.

Mixed training adds real nonclaims with empty-set targets. Structural masks
exclude padding and invalid candidates. The corpus has complete supervision
and no uncertain records. Complete-triplet negatives are drawn only from
the predicted Cartesian pool, while exact positive triplets remain active
after gold injection.

For SPN, unmatched queries receive no-object targets only when supervision
is complete and every gold record is reachable. Under predicted-only
training, unreachable gold records suppress these unmatched no-object
targets. On nonclaims, SPN receives no-object targets, pairwise heads
supervise available pairs, and MLP has candidate loss only when all three
role pools are nonempty.

\subsection{Decoding and model selection}
\label{sec:extended-heads}
\label{sec:extended-selection}
\label{sec:implementation-hyperparameters}
\paragraph{Hard-negative objective.}
Let $b(z,y)$ be BCE for logit $z$ and label $y$. For a valid prediction
inventory of type $T$, let $\mathcal{P}$ and $\mathcal{N}$ be its positive and eligible
negative items, and let $\mathcal{H}_{\rho}$ contain the
$\min\{|\mathcal{N}|,\lceil\rho\max(1,|\mathcal{P}|)\rceil\}$ negatives
with the largest BCE. The shared objective is
\[
\mathcal{L}^{\rho}_{T}
=\tfrac{1}{2}\operatorname{mean}_{i\in\mathcal{P}} b(z_i,1)
+\tfrac{1}{2}\operatorname{mean}_{j\in\mathcal{H}_{\rho}} b(z_j,0).
\]
Empty groups contribute zero without rescaling the other term. Examples
with no positives still use up to $\lceil\rho\rceil$ available negatives.

\paragraph{Decoding.}
Dense searches three decoder policies: all passing triplets, the best per
value, or additionally the best per entity--attribute pair. Strict SpERT
uses the minimum of its three link probabilities, and MLP retains all
triplets above threshold. SPN combines presence probability with the
geometric mean of its three selected pointer probabilities, then thresholds
and deduplicates records, with a maximum of ten records.

\paragraph{Model selection.}
The four heads, two candidate-supervision regimes, two training populations,
two selection objectives, and five paired seeds yield 160 independent
training runs. Each has independent optimization, stopping, checkpoint, and
threshold selection. All decisions use the same validation claim passages.
R@P maximizes recall at precision $\geq77.78\%$, with maximum-F1 fallback
if infeasible. All 80 R@P runs met this floor. The other 80 runs
independently maximize F1. Test is reporting-only.
The gate is validation-selected and fixed across heads
and seeds. Gating masks saved outputs without changing extraction checkpoints.

\subsection{Diagnostic interventions}
\label{sec:diagnostic-protocols}
Gold-candidate oracles supply exact role spans while holding the grouping
checkpoint, threshold, and decoder fixed. They jointly restore missing spans
and remove false candidates. SPN false-candidate removal retains only correct candidates
already present in the predicted pool, so no missing gold span is restored.
Both interventions require gold information and are not deployable inference.

The Dense/MLP structured-margin ablation adds weight 1 times a hinge with
margin 1 to the native objective:
\[
\mathcal{L}_{\mathrm{margin}}=
\operatorname{mean}_{g,c}\max(0,1+z_c-z_g).
\]
For each gold triplet $g$, $c$ ranges over the hardest available negative
sharing its value and the hardest sharing its entity--attribute pair.
Other gold triplets are excluded from these negative pools. Here $z_g$ and
$z_c$ are the complete-triplet scores, and the mean uses available
comparisons. The ablation does not replace the native BCE or modify Strict
SpERT or SPN.

\subsection{Baseline and metric protocol}
\label{sec:baseline-protocol}
GLiNER2.5 and NuExtract 2.0 2B are evaluated without task fine-tuning.
GLiNER uses a grouped-record schema with entity, attribute, and value
fields: each record requires one entity and permits at most one attribute
and one value. Only complete records are scored, with record confidence
equal to the minimum field confidence. We report the native threshold of
0.50 and a threshold of 0.70 selected from $\{0.05, 0.10, \ldots, 0.95\}$
by validation exact-EAV F1. Test data are not used for calibration. Schema
descriptions and decoding rules are fixed before validation, without
demonstrations.

Both LLM baselines use the same commercially
hosted frontier LLM, queried through an API for structured EAV extraction.
Each request contains one passage and requires JSON containing an
\texttt{eavs} array of records with entity, attribute, and value fields.
Both runs use low reasoning effort, the lowest the model supports, a maximum of 1,024 output tokens, and
no explicit temperature or top-p override. Neither uses task fine-tuning or
labeled demonstrations.

The generic prompt requests all complete, explicit EAV records, with
nonempty verbatim strings for each field and an empty array when none is
present. It prohibits inferring missing fields or normalizing wording, but
does not supply the corpus-specific annotation policy. The policy-guided
prompt additionally receives the annotation and audit rules used for human
labeling (Appendix~\ref{sec:corpus-construction}). These require contiguous
spans; omit nonsemantic leading articles; permit entity--attribute overlap
while keeping values disjoint from both; separate adjacent prenominal values
from attributes; preserve correct role associations; include every explicit
EAV, including those in conditions or contextual clauses; and exclude
relations with implicit roles. The comparison therefore evaluates supplying
the labeling policy while holding the model and inference settings fixed.
Prompts and output schema are frozen before test. These generated records
are baseline predictions evaluated against human-authored gold. The LLM does
not supply the corpus's training, validation, or test labels.

Exact complete-record matching requires all role spans and their association
to match. Same-role containment and overlap diagnose boundary sensitivity.
Metrics are computed per seed before reporting their arithmetic mean and
sample standard deviation. Paired changes are computed within seed before
aggregation. The gate and zero-shot baselines are single runs.

\subsection{Model size}
\label{sec:model-size}
Table~\ref{tab:model-size} separates the shared highlighter from each
alternative grouping head. The GLiNER2.5-base checkpoint contains
193,581,591 parameters, and the NuExtract 2.0 2B checkpoint contains
2,208,985,600, including its vision component. These are full checkpoint
counts from the public metadata for the revisions used in our experiments.
Head counts are recorded trainable parameters during grouping training. The
separately fine-tuned highlighter is frozen at that stage but remains part
of the inference model. Each extractor uses one head. Total size does not by
itself measure latency or active computation.

Gate-on configurations additionally load a separate ModernBERT-base encoder
and its structural-feature embeddings and classifier. The public backbone is
approximately 149M parameters. The complete task-specific gate count was not
recorded, so we do not report an exact gated-pipeline total. No parameter
count is available for the hosted LLM baseline.
\begin{table*}[!t]
\centering
\footnotesize
\setlength{\tabcolsep}{3pt}
\renewcommand{\arraystretch}{1.12}
\begin{tabular*}{\textwidth}{@{\extracolsep{\fill}}lrrr@{}}
\hline
System & Highlighter (M) & Recorded head parameters & Total (M) \\
\hline
GLiNER + Dense & 193.582 & 1,157,477 & 194.739 \\
GLiNER + Strict SpERT & 193.582 & 1,416,641 & 194.998 \\
GLiNER + MLP & 193.582 & 231,425 & 193.813 \\
GLiNER + SPN & 193.582 & 1,502,635 & 195.084 \\
GLiNER zero-shot (both thresholds) & 193.582 & -- & 193.582 \\
NuExtract 2.0 2B & -- & -- & 2,208.986 \\
Commercial LLM (both prompts) & -- & -- & Not available \\
\hline
\end{tabular*}
\caption{Parameter counts, with totals rounded to millions (M $=10^6$). Extractor totals include GLiNER and one grouping head. The optional gate is excluded.}
\label{tab:model-size}
\end{table*}

\section{Supplementary Results}
\label{sec:supplementary-results}
All P/R/F1 values are percentages. Aggregate seeded results report mean $\pm$ sample
standard deviation over five seeds, and paired changes are percentage points.
The main-paper tables remain the primary extraction comparisons. Paired
differences use unrounded per-seed metrics before averaging, so subtracting
rounded table means can differ by 0.01. Reported standard
deviations describe variation across runs, not statistical significance.

\subsection{Highlighter, candidate availability, and gate}
\label{sec:upstream-results}
Tables~\ref{tab:highlighter-boundaries} and~\ref{tab:highlighter-seeds}
evaluate role spans, rather than complete EAV records. Each highlighter is
fine-tuned independently. Its checkpoint and one shared role threshold are
selected for exact-span validation F1 using thresholds from 0.05 to 0.95
in steps of 0.05, then fixed for test. Containment and overlap rescore the
same predictions with relaxed boundary matching. Test F1 rises from 85.27
under exact matching to 88.54 under containment and 90.96 under overlap,
showing that boundary disagreement accounts for some span errors.

Table~\ref{tab:candidate-reachability} instead uses the broader grouping
pool at floor 0.05 and cap 16. For each seed, it counts gold records whose
three exact role spans are all retained, divided by all gold records.
Its test value of $91.05\pm1.78\%$ is a ceiling on exact-EAV recall before
grouping, but it does not measure whether those spans are associated correctly.

Table~\ref{tab:gate-results} evaluates the single claim gate
(seed 1729), using real claims and nonclaims and excluding synthetic rewrites.
Its checkpoint and threshold maximize validation claim recall subject to
precision of at least 85\%, then remain fixed for test. Claims are the
positive class. Specificity measures rejection of nonclaims, accuracy
measures all correct passage decisions, and F2 weights recall more than F1.
The gate retains all 115 validation claims and 113 of 115 test claims,
while rejecting 158 of 163 validation nonclaims and 154 of 164 test nonclaims.
These passage counts are distinct from EAV-record TP/FP/FN counts.
\begin{table*}[!t]
\centering
\footnotesize
\setlength{\tabcolsep}{3pt}
\renewcommand{\arraystretch}{1.12}
\begin{tabular*}{\textwidth}{@{\extracolsep{\fill}}lrrrrrr@{}}
\hline
& \multicolumn{3}{c}{Validation} & \multicolumn{3}{c}{Test} \\\cline{2-4}\cline{5-7}
Criterion & P & R & F1 & P & R & F1 \\
\hline
Exact span & $89.66\pm1.71$ & $83.12\pm1.30$ & $86.25\pm0.44$ & $89.91\pm1.70$ & $81.13\pm1.79$ & $85.27\pm0.66$ \\
Same-role containment & $92.77\pm1.55$ & $86.01\pm1.46$ & $89.24\pm0.31$ & $93.35\pm1.25$ & $84.25\pm2.18$ & $88.54\pm0.77$ \\
Same-role overlap & $94.99\pm1.25$ & $88.07\pm1.81$ & $91.38\pm0.50$ & $95.90\pm0.98$ & $86.56\pm2.51$ & $90.96\pm1.02$ \\
\hline
\end{tabular*}
\caption{Fine-tuned highlighter performance under exact, containment, and overlap matching.}
\label{tab:highlighter-boundaries}
\end{table*}

\begin{table*}[!t]
\centering
\footnotesize
\setlength{\tabcolsep}{3pt}
\renewcommand{\arraystretch}{1.12}
\begin{tabular*}{\textwidth}{@{\extracolsep{\fill}}lrrrrrr@{}}
\hline
& \multicolumn{3}{c}{Validation} & \multicolumn{3}{c}{Test} \\\cline{2-4}\cline{5-7}
Seed & P & R & F1 & P & R & F1 \\
\hline
13 & 91.73 & 81.42 & 86.27 & 91.99 & 78.54 & 84.73 \\
42 & 87.71 & 85.09 & 86.38 & 87.34 & 83.02 & 85.13 \\
1729 & 89.60 & 83.03 & 86.19 & 90.29 & 81.13 & 85.47 \\
2026 & 88.29 & 83.03 & 85.58 & 90.44 & 82.55 & 86.31 \\
31415 & 90.95 & 83.03 & 86.81 & 89.50 & 80.42 & 84.72 \\
\hline
Mean $\pm$ SD & $89.66\pm1.71$ & $83.12\pm1.30$ & $86.25\pm0.44$ & $89.91\pm1.70$ & $81.13\pm1.79$ & $85.27\pm0.66$ \\
\hline
\end{tabular*}
\caption{Fine-tuned GLiNER2.5 exact-span P/R/F1 (\%) per seed and aggregate (mean $\pm$ sample SD). Standalone thresholds are validation-selected and fixed for test. Grouping uses the 0.05 candidate floor.}
\label{tab:highlighter-seeds}
\end{table*}

\begin{table*}[!t]
\centering
\footnotesize
\setlength{\tabcolsep}{3pt}
\renewcommand{\arraystretch}{1.12}
\begin{tabular*}{\textwidth}{@{\extracolsep{\fill}}lrr@{}}
\hline
Candidate criterion & Validation & Test \\
\hline
All three exact gold spans available & $90.13\pm1.25$ & $91.05\pm1.78$ \\
\hline
\end{tabular*}
\caption{Complete-record candidate availability at floor 0.05 and cap 16, which bounds exact-EAV recall.}
\label{tab:candidate-reachability}
\end{table*}
\begin{table*}[!t]
\centering
\footnotesize
\setlength{\tabcolsep}{3pt}
\renewcommand{\arraystretch}{1.12}
\begin{tabular*}{\textwidth}{@{\extracolsep{\fill}}lrrrrrrr@{}}
\hline
Split & P & R & F1 & F2 & Specificity & Accuracy & TP/FP/FN/TN \\
\hline
Validation & 95.83 & 100.00 & 97.87 & 99.14 & 96.93 & 98.20 & 115/5/0/158 \\
Test & 91.87 & 98.26 & 94.96 & 96.91 & 93.90 & 95.70 & 113/10/2/154 \\
\hline
\end{tabular*}
\caption{ModernBERT claim gate with a fixed, validation-selected threshold.}
\label{tab:gate-results}
\end{table*}

\subsection{Full factorial grouping comparisons}
\label{sec:base-factorial-results}
Tables~\ref{tab:study-s1}--\ref{tab:study-s4} cross two training candidate
inventories with two validation-selection objectives. Gold-plus-predicted
training adds missing annotated spans, while predicted-only training uses the
highlighter's spans. Ordinary evaluation uses predicted spans in both cases.
Comparing Tables~\ref{tab:study-s1} and~\ref{tab:study-s2}, or
Tables~\ref{tab:study-s3} and~\ref{tab:study-s4}, changes candidate supervision.
Comparing Tables~\ref{tab:study-s1} and~\ref{tab:study-s3}, or
Tables~\ref{tab:study-s2} and~\ref{tab:study-s4}, changes R@P to maximum-F1
selection while retaining the head's native training loss. These are
independently trained and validation-selected runs, not threshold
changes applied to one fixed checkpoint.

Claim-only rows use claim-only training and evaluation. Mixed rows use mixed
training and the full mixed evaluation stream. Comparing these rows changes
both training and evaluation populations, so it does not isolate the effect
of adding nonclaims during training. Gate-on and gate-off rows, however,
share checkpoints, thresholds, and evaluation passages.

Selection effects depend on the head. For predicted-only mixed training
with the gate on, maximum-F1 selection raises mean test F1 from 57.39 to
61.19 for MLP, but lowers it from 65.57 to 64.87 for Dense. Optimizing
validation F1 does not guarantee higher held-out F1.
\begin{table*}[!t]
\centering
\footnotesize
\setlength{\tabcolsep}{3pt}
\renewcommand{\arraystretch}{1.12}
\begin{tabular*}{\textwidth}{@{\extracolsep{\fill}}llrrrrrr@{}}
\hline
& & \multicolumn{3}{c}{Validation} & \multicolumn{3}{c}{Test} \\\cline{3-5}\cline{6-8}
Head & Condition & P & R & F1 & P & R & F1 \\
\hline
Dense & Claim-only & $77.99\pm0.14$ & $63.59\pm5.90$ & $69.93\pm3.67$ & $72.17\pm2.95$ & $59.08\pm3.17$ & $64.86\pm0.95$ \\
Dense & Mixed / off & $74.43\pm1.16$ & $67.18\pm2.15$ & $70.61\pm1.60$ & $66.19\pm3.24$ & $60.66\pm1.83$ & $63.25\pm1.62$ \\
Dense & Mixed / on & $76.83\pm0.15$ & $67.18\pm2.15$ & $71.67\pm1.25$ & $71.02\pm3.93$ & $58.68\pm1.83$ & $64.19\pm1.46$ \\
Strict SpERT & Claim-only & $78.06\pm0.11$ & $62.05\pm3.12$ & $69.11\pm1.95$ & $73.91\pm1.86$ & $55.00\pm2.96$ & $63.02\pm1.92$ \\
Strict SpERT & Mixed / off & $76.73\pm0.74$ & $54.23\pm10.85$ & $63.06\pm7.70$ & $73.96\pm1.86$ & $47.50\pm5.31$ & $57.67\pm3.62$ \\
Strict SpERT & Mixed / on & $77.33\pm0.46$ & $54.23\pm10.85$ & $63.25\pm7.68$ & $77.00\pm1.16$ & $45.66\pm5.21$ & $57.17\pm3.98$ \\
MLP & Claim-only & $78.68\pm1.00$ & $45.90\pm2.15$ & $57.95\pm1.84$ & $79.44\pm1.89$ & $46.71\pm0.93$ & $58.82\pm1.09$ \\
MLP & Mixed / off & $76.63\pm0.55$ & $48.33\pm3.67$ & $59.21\pm2.77$ & $72.61\pm4.53$ & $46.32\pm2.35$ & $56.45\pm1.44$ \\
MLP & Mixed / on & $77.62\pm0.89$ & $48.33\pm3.67$ & $59.49\pm2.61$ & $76.43\pm4.83$ & $44.61\pm2.15$ & $56.21\pm0.83$ \\
SPN & Claim-only & $78.11\pm0.20$ & $58.59\pm5.12$ & $66.86\pm3.42$ & $70.28\pm5.96$ & $52.37\pm3.56$ & $59.85\pm2.83$ \\
SPN & Mixed / off & $74.09\pm1.90$ & $63.85\pm4.50$ & $68.54\pm3.12$ & $64.65\pm1.34$ & $56.32\pm3.37$ & $60.16\pm2.21$ \\
SPN & Mixed / on & $76.50\pm0.37$ & $63.85\pm4.50$ & $69.53\pm2.72$ & $68.61\pm1.33$ & $54.34\pm3.37$ & $60.60\pm2.28$ \\
\hline
\end{tabular*}
\caption{Gold-plus-predicted supervision, recall-at-precision selection.}
\label{tab:study-s1}
\end{table*}
\begin{table*}[!t]
\centering
\footnotesize
\setlength{\tabcolsep}{3pt}
\renewcommand{\arraystretch}{1.12}
\begin{tabular*}{\textwidth}{@{\extracolsep{\fill}}llrrrrrr@{}}
\hline
& & \multicolumn{3}{c}{Validation} & \multicolumn{3}{c}{Test} \\\cline{3-5}\cline{6-8}
Head & Condition & P & R & F1 & P & R & F1 \\
\hline
Dense & Claim-only & $78.07\pm0.19$ & $64.36\pm3.84$ & $70.51\pm2.34$ & $74.28\pm1.48$ & $61.05\pm1.70$ & $67.00\pm0.93$ \\
Dense & Mixed / off & $74.59\pm0.59$ & $65.90\pm1.78$ & $69.97\pm1.21$ & $65.71\pm2.03$ & $61.45\pm1.10$ & $63.50\pm1.46$ \\
Dense & Mixed / on & $76.95\pm0.16$ & $65.90\pm1.78$ & $70.98\pm1.04$ & $73.10\pm3.04$ & $59.47\pm1.10$ & $65.57\pm1.70$ \\
Strict SpERT & Claim-only & $78.04\pm0.16$ & $63.33\pm2.15$ & $69.91\pm1.34$ & $75.56\pm1.94$ & $57.76\pm5.21$ & $65.32\pm2.93$ \\
Strict SpERT & Mixed / off & $76.45\pm0.95$ & $62.05\pm2.10$ & $68.49\pm1.62$ & $75.35\pm5.08$ & $52.76\pm1.70$ & $62.01\pm2.36$ \\
Strict SpERT & Mixed / on & $77.18\pm0.67$ & $62.05\pm2.10$ & $68.78\pm1.53$ & $77.55\pm4.54$ & $50.79\pm1.70$ & $61.34\pm2.17$ \\
MLP & Claim-only & $78.62\pm0.95$ & $46.15\pm3.01$ & $58.11\pm2.32$ & $75.66\pm3.39$ & $46.84\pm1.70$ & $57.84\pm1.98$ \\
MLP & Mixed / off & $76.34\pm0.73$ & $48.33\pm2.70$ & $59.15\pm1.85$ & $73.29\pm0.74$ & $47.63\pm2.01$ & $57.72\pm1.48$ \\
MLP & Mixed / on & $76.95\pm0.49$ & $48.33\pm2.70$ & $59.33\pm1.94$ & $77.27\pm1.29$ & $45.66\pm2.01$ & $57.39\pm1.83$ \\
SPN & Claim-only & $78.11\pm0.14$ & $60.38\pm2.37$ & $68.09\pm1.49$ & $68.14\pm0.94$ & $55.92\pm2.71$ & $61.39\pm1.45$ \\
SPN & Mixed / off & $75.30\pm2.14$ & $61.03\pm4.50$ & $67.36\pm3.26$ & $65.23\pm3.34$ & $53.95\pm3.63$ & $59.01\pm3.03$ \\
SPN & Mixed / on & $76.54\pm0.43$ & $61.03\pm4.50$ & $67.83\pm2.71$ & $68.02\pm2.79$ & $51.97\pm3.63$ & $58.87\pm2.86$ \\
\hline
\end{tabular*}
\caption{Predicted-only supervision, recall-at-precision selection.}
\label{tab:study-s2}
\end{table*}

\begin{table*}[!t]
\centering
\footnotesize
\setlength{\tabcolsep}{3pt}
\renewcommand{\arraystretch}{1.12}
\begin{tabular*}{\textwidth}{@{\extracolsep{\fill}}llrrrrrr@{}}
\hline
& & \multicolumn{3}{c}{Validation} & \multicolumn{3}{c}{Test} \\\cline{3-5}\cline{6-8}
Head & Condition & P & R & F1 & P & R & F1 \\
\hline
Dense & Claim-only & $76.23\pm1.57$ & $68.59\pm2.56$ & $72.19\pm1.69$ & $69.52\pm2.25$ & $63.16\pm1.23$ & $66.17\pm1.21$ \\
Dense & Mixed / off & $73.91\pm7.63$ & $67.44\pm1.60$ & $70.34\pm3.61$ & $64.96\pm5.26$ & $59.87\pm3.22$ & $62.12\pm1.99$ \\
Dense & Mixed / on & $78.49\pm2.98$ & $67.44\pm1.60$ & $72.51\pm1.48$ & $72.70\pm1.71$ & $57.89\pm3.22$ & $64.39\pm1.47$ \\
Strict SpERT & Claim-only & $72.21\pm4.15$ & $67.05\pm2.59$ & $69.44\pm1.80$ & $67.79\pm5.33$ & $61.97\pm3.85$ & $64.51\pm1.10$ \\
Strict SpERT & Mixed / off & $73.90\pm4.81$ & $65.13\pm2.29$ & $69.10\pm1.00$ & $68.45\pm6.13$ & $55.79\pm4.61$ & $61.17\pm2.05$ \\
Strict SpERT & Mixed / on & $74.44\pm4.90$ & $65.13\pm2.29$ & $69.34\pm1.01$ & $71.15\pm5.15$ & $53.82\pm4.61$ & $61.04\pm2.36$ \\
MLP & Claim-only & $64.32\pm4.45$ & $57.05\pm2.56$ & $60.33\pm1.47$ & $61.42\pm7.54$ & $56.18\pm2.21$ & $58.43\pm2.84$ \\
MLP & Mixed / off & $65.44\pm6.83$ & $63.21\pm3.47$ & $64.02\pm2.12$ & $62.09\pm8.11$ & $57.37\pm3.88$ & $59.29\pm3.39$ \\
MLP & Mixed / on & $66.26\pm6.19$ & $63.21\pm3.47$ & $64.46\pm1.95$ & $64.82\pm7.40$ & $55.39\pm3.88$ & $59.45\pm3.08$ \\
SPN & Claim-only & $72.88\pm4.16$ & $66.67\pm1.76$ & $69.55\pm1.49$ & $63.87\pm0.79$ & $57.89\pm3.35$ & $60.69\pm1.80$ \\
SPN & Mixed / off & $72.78\pm1.83$ & $66.28\pm2.99$ & $69.33\pm1.51$ & $62.17\pm3.39$ & $58.68\pm1.83$ & $60.33\pm2.00$ \\
SPN & Mixed / on & $74.56\pm1.80$ & $66.28\pm2.99$ & $70.13\pm1.57$ & $65.85\pm3.50$ & $56.71\pm1.83$ & $60.89\pm1.90$ \\
\hline
\end{tabular*}
\caption{Gold-plus-predicted supervision, maximum-F1 selection.}
\label{tab:study-s3}
\end{table*}
\begin{table*}[!t]
\centering
\footnotesize
\setlength{\tabcolsep}{3pt}
\renewcommand{\arraystretch}{1.12}
\begin{tabular*}{\textwidth}{@{\extracolsep{\fill}}llrrrrrr@{}}
\hline
& & \multicolumn{3}{c}{Validation} & \multicolumn{3}{c}{Test} \\\cline{3-5}\cline{6-8}
Head & Condition & P & R & F1 & P & R & F1 \\
\hline
Dense & Claim-only & $76.15\pm2.90$ & $67.95\pm1.01$ & $71.78\pm1.10$ & $69.73\pm4.96$ & $61.84\pm2.08$ & $65.46\pm2.43$ \\
Dense & Mixed / off & $76.17\pm3.28$ & $67.18\pm1.60$ & $71.36\pm1.64$ & $66.87\pm5.05$ & $60.79\pm1.58$ & $63.57\pm2.00$ \\
Dense & Mixed / on & $77.94\pm2.77$ & $67.18\pm1.60$ & $72.13\pm1.43$ & $72.50\pm4.78$ & $58.82\pm1.58$ & $64.87\pm1.86$ \\
Strict SpERT & Claim-only & $74.86\pm6.12$ & $66.92\pm3.81$ & $70.43\pm1.47$ & $70.29\pm7.93$ & $58.82\pm4.25$ & $63.62\pm1.03$ \\
Strict SpERT & Mixed / off & $72.77\pm2.65$ & $66.41\pm1.67$ & $69.40\pm0.75$ & $66.40\pm3.71$ & $60.26\pm4.10$ & $63.02\pm1.71$ \\
Strict SpERT & Mixed / on & $73.38\pm2.65$ & $66.41\pm1.67$ & $69.68\pm0.84$ & $70.34\pm4.23$ & $58.29\pm4.10$ & $63.58\pm1.98$ \\
MLP & Claim-only & $65.34\pm6.61$ & $59.10\pm4.74$ & $61.72\pm2.24$ & $64.36\pm6.14$ & $56.97\pm4.85$ & $60.10\pm2.52$ \\
MLP & Mixed / off & $70.51\pm3.47$ & $63.72\pm2.29$ & $66.86\pm1.07$ & $65.38\pm3.61$ & $57.37\pm1.83$ & $61.09\pm2.34$ \\
MLP & Mixed / on & $71.26\pm2.98$ & $63.72\pm2.29$ & $67.21\pm0.93$ & $67.78\pm2.72$ & $55.79\pm1.94$ & $61.19\pm1.99$ \\
SPN & Claim-only & $77.04\pm4.52$ & $63.08\pm2.01$ & $69.27\pm1.26$ & $66.26\pm4.65$ & $57.24\pm3.01$ & $61.34\pm2.87$ \\
SPN & Mixed / off & $72.52\pm2.49$ & $66.92\pm4.22$ & $69.51\pm2.12$ & $62.87\pm1.49$ & $58.29\pm2.35$ & $60.46\pm1.42$ \\
SPN & Mixed / on & $73.70\pm2.62$ & $66.92\pm4.22$ & $70.03\pm1.66$ & $65.94\pm2.20$ & $56.32\pm2.35$ & $60.70\pm1.21$ \\
\hline
\end{tabular*}
\caption{Predicted-only supervision, maximum-F1 selection.}
\label{tab:study-s4}
\end{table*}

\subsection{Selected paired ablations}
\label{sec:base-ablations}
\paragraph{Training candidate supervision.}
Table~\ref{tab:ablation-supervision} subtracts gold-plus-predicted from
predicted-only F1 within each seed, holding the head, mixed training
population, R@P selection rule, and gate condition fixed. Both arms are
trained and selected separately and evaluated with predicted candidates.
Mean test F1 increases for Dense, Strict SpERT, and MLP, but decreases for
SPN under both gate conditions. Adding gold spans during training therefore
does not help every grouping head.

\paragraph{Claim gate.}
Table~\ref{tab:ablation-gate} applies the same fixed gate to each model's
saved outputs and subtracts gate-off from gate-on metrics. No head is
retrained or retuned. Validation recall is unchanged because the gate
rejects no validation claims. On test, mean precision increases in all eight
conditions, while recall falls by 1.71--1.97 points. F1 can increase or
decrease, depending on the balance between removed false records and lost
correct records. Variation across seeds is conditional on this one gate.

\paragraph{Structured-margin training.}
Tables~\ref{tab:margin-full} and~\ref{tab:margin-deltas} compare the native
loss with the added hinge term in Appendix~\ref{sec:diagnostic-protocols}.
Both arms use five paired seeds, mixed training, maximum-F1 selection, and
the fixed gate. Dense uses gold-plus-predicted supervision, and MLP uses
predicted-only supervision. The margin arms are trained with the additional
loss and independently selected on validation. They are not inference-time
rescoring. The native controls are the corresponding maximum-F1 runs,
not the main paper's R@P runs. Paired mean test F1 changes are
$+1.04\pm2.09$ for Dense and $-1.46\pm3.99$ for MLP: the added objective
provides no consistent improvement across these two settings.
\begin{table*}[!t]
\centering
\footnotesize
\setlength{\tabcolsep}{3pt}
\renewcommand{\arraystretch}{1.12}
\begin{tabular*}{\textwidth}{@{\extracolsep{\fill}}llrr@{}}
\hline
Head & Condition & Validation $\Delta$F1 & Test $\Delta$F1 \\
\hline
Dense & mixed/off & $-0.64\pm0.59$ & $+0.25\pm1.75$ \\
Dense & mixed/gated & $-0.68\pm0.63$ & $+1.38\pm1.80$ \\
Strict SpERT & mixed/off & $+5.43\pm7.67$ & $+4.34\pm4.52$ \\
Strict SpERT & mixed/gated & $+5.54\pm7.58$ & $+4.17\pm4.91$ \\
MLP & mixed/off & $-0.06\pm3.69$ & $+1.27\pm2.85$ \\
MLP & mixed/gated & $-0.16\pm3.46$ & $+1.17\pm2.57$ \\
SPN & mixed/off & $-1.17\pm1.48$ & $-1.15\pm1.47$ \\
SPN & mixed/gated & $-1.70\pm1.48$ & $-1.73\pm1.22$ \\
\hline
\end{tabular*}
\caption{Predicted-only minus gold-plus-predicted F1 for mixed-trained R@P heads (paired).}
\label{tab:ablation-supervision}
\end{table*}
\begin{table*}[!t]
\centering
\footnotesize
\setlength{\tabcolsep}{3pt}
\renewcommand{\arraystretch}{1.12}
\begin{tabular*}{\textwidth}{@{\extracolsep{\fill}}llrrrrrr@{}}
\hline
& & \multicolumn{3}{c}{Validation} & \multicolumn{3}{c}{Test} \\\cline{3-5}\cline{6-8}
Supervision & Head & $\Delta$P & $\Delta$R & $\Delta$F1 & $\Delta$P & $\Delta$R & $\Delta$F1 \\
\hline
gold+pred & Dense & $+2.41\pm1.14$ & $0.00\pm0.00$ & $+1.06\pm0.49$ & $+4.83\pm1.53$ & $-1.97\pm0.00$ & $+0.94\pm0.54$ \\
gold+pred & Strict SpERT & $+0.60\pm0.73$ & $0.00\pm0.00$ & $+0.19\pm0.19$ & $+3.04\pm1.08$ & $-1.84\pm0.29$ & $-0.50\pm0.37$ \\
gold+pred & MLP & $+0.99\pm1.06$ & $0.00\pm0.00$ & $+0.28\pm0.30$ & $+3.82\pm1.79$ & $-1.71\pm0.36$ & $-0.24\pm0.72$ \\
gold+pred & SPN & $+2.41\pm1.98$ & $0.00\pm0.00$ & $+1.00\pm0.76$ & $+3.96\pm0.38$ & $-1.97\pm0.00$ & $+0.45\pm0.17$ \\
pred-only & Dense & $+2.35\pm0.63$ & $0.00\pm0.00$ & $+1.01\pm0.26$ & $+7.39\pm1.48$ & $-1.97\pm0.00$ & $+2.07\pm0.54$ \\
pred-only & Strict SpERT & $+0.73\pm0.28$ & $0.00\pm0.00$ & $+0.29\pm0.10$ & $+2.20\pm0.79$ & $-1.97\pm0.00$ & $-0.67\pm0.36$ \\
pred-only & MLP & $+0.61\pm0.63$ & $0.00\pm0.00$ & $+0.19\pm0.20$ & $+3.98\pm1.08$ & $-1.97\pm0.00$ & $-0.33\pm0.39$ \\
pred-only & SPN & $+1.24\pm2.48$ & $0.00\pm0.00$ & $+0.47\pm0.92$ & $+2.78\pm0.90$ & $-1.97\pm0.00$ & $-0.14\pm0.34$ \\
\hline
\end{tabular*}
\caption{Gate-on minus gate-off P/R/F1 for mixed-trained R@P heads (paired).}
\label{tab:ablation-gate}
\end{table*}
\begin{table*}[!t]
\centering
\footnotesize
\setlength{\tabcolsep}{3pt}
\renewcommand{\arraystretch}{1.12}
\begin{tabular*}{\textwidth}{@{\extracolsep{\fill}}llrrrrrr@{}}
\hline
& & \multicolumn{3}{c}{Validation} & \multicolumn{3}{c}{Test} \\\cline{3-5}\cline{6-8}
Head & Condition & P & R & F1 & P & R & F1 \\
\hline
Dense & native & $78.49\pm2.98$ & $67.44\pm1.60$ & $72.51\pm1.48$ & $72.70\pm1.71$ & $57.89\pm3.22$ & $64.39\pm1.47$ \\
Dense & margin & $78.96\pm0.77$ & $69.74\pm0.54$ & $74.06\pm0.38$ & $71.44\pm2.15$ & $60.39\pm2.15$ & $65.42\pm1.53$ \\
MLP & native & $71.26\pm2.98$ & $63.72\pm2.29$ & $67.21\pm0.93$ & $67.78\pm2.72$ & $55.79\pm1.94$ & $61.19\pm1.99$ \\
MLP & margin & $72.50\pm4.57$ & $61.28\pm4.36$ & $66.23\pm1.88$ & $68.17\pm3.12$ & $53.55\pm5.90$ & $59.72\pm2.60$ \\
\hline
\end{tabular*}
\caption{Margin versus native loss under mixed training, gate on, maximum-F1 selection: Dense uses gold-plus-predicted supervision, and MLP uses predicted-only supervision.}
\label{tab:margin-full}
\end{table*}
\begin{table*}[!t]
\centering
\footnotesize
\setlength{\tabcolsep}{3pt}
\renewcommand{\arraystretch}{1.12}
\begin{tabular*}{\textwidth}{@{\extracolsep{\fill}}lrr@{}}
\hline
Head & Validation $\Delta$F1 & Test $\Delta$F1 \\
\hline
Dense & $+1.55\pm1.57$ & $+1.04\pm2.09$ \\
MLP & $-0.98\pm1.78$ & $-1.46\pm3.99$ \\
\hline
\end{tabular*}
\caption{Margin-minus-native F1, paired by seed.}
\label{tab:margin-deltas}
\end{table*}

\subsection{Exploratory paired significance tests}
\label{sec:significance-tests}
Table~\ref{tab:significance} reports retrospective, exploratory two-sided
paired $t$-tests across five matched seeds ($\mathrm{df}=4$). The focused
comparisons were specified after inspecting the broader results. We select a
shared R@P supervision setting by averaging validation claim-passage recall
equally across the four heads and five seeds, requiring each head--seed
operating point to satisfy $P\geq77.78\%$. Both settings satisfy this
requirement. Mean recall is 59.33\% for predicted-only and 58.40\% for
gold-plus-predicted supervision. Within predicted-only supervision, Dense
has the highest mean validation recall. This selects a shared comparison
setting, not each head's individual optimum: Dense alone has higher
validation recall with gold-plus-predicted supervision.

All test comparisons use mixed-trained heads, predicted candidates at
inference, and the full mixed stream with the gate off. Head comparisons
hold predicted-only supervision and R@P fixed. Dense's supervision ablation
holds R@P fixed, and its policy ablation holds predicted-only supervision fixed.
The latter compares separately trained runs whose scheduling,
stopping, checkpoint, and threshold choices follow R@P or maximum F1. It is
not a threshold-only replay.

Dense gains recall over Strict SpERT and MLP, and F1 over MLP, while losing
precision to MLP. No Dense--SPN difference or Dense supervision/policy
ablation reaches significance after correction. These tests characterize
seed variability on a fixed corpus, not uncertainty from sampling new
documents. The $t$-test's normality assumption cannot be assessed reliably
with five seeds. An exact sign-flip sensitivity analysis yields no two-sided
$p<0.05$, since its minimum attainable $p$-value with five pairs is 0.0625.
Nonsignificance does not establish equivalence.
\begin{table*}[!t]
\centering
\footnotesize
\setlength{\tabcolsep}{3pt}
\renewcommand{\arraystretch}{1.12}
\begin{tabular*}{\textwidth}{@{\extracolsep{\fill}}lrrr@{}}
\hline
Comparison: first minus second & $\Delta$P ($p_{\mathrm{adj}}$) & $\Delta$R ($p_{\mathrm{adj}}$) & $\Delta$F1 ($p_{\mathrm{adj}}$) \\
\hline
Dense $-$ Strict SpERT & $-9.64$ (0.1534) & $\mathbf{+8.68}$ \textbf{(0.0139)} & $+1.49$ (1.0000) \\
Dense $-$ MLP & $\mathbf{-7.58}$ \textbf{(0.0412)} & $\mathbf{+13.82}$ \textbf{(0.0020)} & $\mathbf{+5.79}$ \textbf{(0.0409)} \\
Dense $-$ SPN & $+0.48$ (1.0000) & $+7.50$ (0.1269) & $+4.49$ (0.5094) \\
Dense: predicted-only $-$ gold+predicted & $-0.48$ (1.0000) & $+0.79$ (1.0000) & $+0.25$ (1.0000) \\
Dense: R@P $-$ Max-F1 & $-1.16$ (1.0000) & $+0.66$ (1.0000) & $-0.07$ (1.0000) \\
\hline
\end{tabular*}
\caption{Mean paired test differences (percentage points). Parentheses give $p$-values Holm-adjusted across all 15 tests. Bold entries satisfy $p_{\mathrm{adj}}<0.05$. Positive differences favor the first configuration.}
\label{tab:significance}
\end{table*}

\subsection{Gold-candidate oracles}
\label{sec:oracle-results}
Tables~\ref{tab:oracle-s1}--\ref{tab:oracle-s4} retain each head trained under
the captioned candidate-supervision and selection setting, then replace its
inference candidate pool with annotated role spans. There is no separate
oracle training or threshold tuning. Predicted and gold-candidate conditions
use the same claim passages with the gate off and fixed checkpoints,
thresholds, and decoders. $\Delta$F1 is gold-candidate minus
predicted-candidate F1, paired by seed. Gold candidates supply role spans,
not gold associations. For mixed-trained heads, predicted F1 differs from
the full mixed-stream tables because nonclaim passages are excluded here.

Across both splits and all reported settings, mean oracle F1 increases for
Dense, MLP, and SPN but decreases for Strict SpERT. SPN has the highest mean
gold-candidate F1 in each matched setting. These results show different
responses to candidate quality under fixed decision rules. Because gold
pools both restore missing spans and remove false candidates, this
comparison alone does not separate availability from competition effects.
\begin{table*}[!t]
\centering
\footnotesize
\setlength{\tabcolsep}{3pt}
\renewcommand{\arraystretch}{1.12}
\begin{tabular*}{\textwidth}{@{\extracolsep{\fill}}lrrrrr@{}}
\hline
Head & Predicted F1 & Gold P & Gold R & Gold F1 & $\Delta$F1 \\
\hline
\hline\multicolumn{6}{l}{\textit{Validation, claim-only training}} \\\hline
Dense & $69.93\pm3.67$ & $97.69\pm1.33$ & $69.62\pm4.59$ & $81.22\pm3.14$ & $+11.29\pm1.31$ \\
Strict SpERT & $69.11\pm1.95$ & $97.42\pm1.48$ & $37.69\pm5.18$ & $54.18\pm5.23$ & $-14.93\pm5.93$ \\
MLP & $57.95\pm1.84$ & $97.07\pm1.29$ & $45.90\pm2.15$ & $62.29\pm1.77$ & $+4.34\pm0.17$ \\
SPN & $66.86\pm3.42$ & $97.32\pm1.56$ & $80.38\pm7.26$ & $87.85\pm4.08$ & $+20.99\pm2.07$ \\
\hline\multicolumn{6}{l}{\textit{Validation, mixed training}} \\\hline
Dense & $72.16\pm1.25$ & $97.06\pm1.31$ & $71.03\pm2.77$ & $81.99\pm1.58$ & $+9.83\pm1.38$ \\
Strict SpERT & $63.54\pm7.70$ & $97.27\pm2.74$ & $37.56\pm11.16$ & $53.26\pm12.16$ & $-10.28\pm5.71$ \\
MLP & $59.92\pm2.69$ & $97.99\pm1.38$ & $48.33\pm3.67$ & $64.65\pm3.13$ & $+4.73\pm0.50$ \\
SPN & $70.17\pm2.78$ & $95.53\pm1.75$ & $82.31\pm2.47$ & $88.42\pm2.04$ & $+18.25\pm2.67$ \\
\hline\multicolumn{6}{l}{\textit{Test, claim-only training}} \\\hline
Dense & $64.86\pm0.95$ & $95.11\pm0.88$ & $66.84\pm4.02$ & $78.46\pm3.00$ & $+13.60\pm2.45$ \\
Strict SpERT & $63.02\pm1.92$ & $98.95\pm1.47$ & $34.08\pm5.41$ & $50.49\pm5.80$ & $-12.53\pm6.57$ \\
MLP & $58.82\pm1.09$ & $98.91\pm1.15$ & $46.97\pm1.00$ & $63.69\pm0.88$ & $+4.86\pm0.80$ \\
SPN & $59.85\pm2.83$ & $96.01\pm2.22$ & $81.84\pm7.76$ & $88.12\pm4.19$ & $+28.27\pm4.94$ \\
\hline\multicolumn{6}{l}{\textit{Test, mixed training}} \\\hline
Dense & $65.74\pm1.38$ & $94.76\pm1.63$ & $66.45\pm2.67$ & $78.09\pm2.04$ & $+12.35\pm2.30$ \\
Strict SpERT & $58.75\pm3.93$ & $98.71\pm2.07$ & $30.79\pm10.08$ & $46.12\pm12.07$ & $-12.63\pm8.50$ \\
MLP & $57.74\pm1.05$ & $97.49\pm3.49$ & $46.45\pm2.44$ & $62.83\pm1.53$ & $+5.09\pm0.96$ \\
SPN & $62.44\pm2.14$ & $92.88\pm1.41$ & $80.39\pm2.05$ & $86.17\pm1.17$ & $+23.73\pm2.75$ \\
\hline
\end{tabular*}
\caption{Gold-candidate oracle: gold-plus-predicted supervision, R@P selection.}
\label{tab:oracle-s1}
\end{table*}
\begin{table*}[!t]
\centering
\footnotesize
\setlength{\tabcolsep}{3pt}
\renewcommand{\arraystretch}{1.12}
\begin{tabular*}{\textwidth}{@{\extracolsep{\fill}}lrrrrr@{}}
\hline
Head & Predicted F1 & Gold P & Gold R & Gold F1 & $\Delta$F1 \\
\hline
\hline\multicolumn{6}{l}{\textit{Validation, claim-only training}} \\\hline
Dense & $70.51\pm2.34$ & $97.26\pm0.68$ & $68.59\pm2.97$ & $80.42\pm2.21$ & $+9.92\pm1.73$ \\
Strict SpERT & $69.91\pm1.34$ & $96.58\pm0.46$ & $43.21\pm5.39$ & $59.54\pm5.21$ & $-10.37\pm4.55$ \\
MLP & $58.11\pm2.32$ & $97.37\pm1.17$ & $46.28\pm2.85$ & $62.68\pm2.37$ & $+4.57\pm0.42$ \\
SPN & $68.09\pm1.49$ & $97.68\pm1.13$ & $85.51\pm2.59$ & $91.17\pm1.35$ & $+23.08\pm1.29$ \\
\hline\multicolumn{6}{l}{\textit{Validation, mixed training}} \\\hline
Dense & $71.48\pm1.04$ & $96.69\pm1.91$ & $70.26\pm1.07$ & $81.37\pm0.61$ & $+9.89\pm1.38$ \\
Strict SpERT & $69.13\pm1.35$ & $93.81\pm1.44$ & $46.28\pm2.92$ & $61.93\pm2.48$ & $-7.20\pm2.60$ \\
MLP & $59.76\pm1.99$ & $97.65\pm0.65$ & $48.33\pm2.70$ & $64.63\pm2.53$ & $+4.87\pm0.56$ \\
SPN & $68.37\pm2.84$ & $93.76\pm2.87$ & $78.72\pm6.32$ & $85.41\pm3.30$ & $+17.05\pm1.97$ \\
\hline\multicolumn{6}{l}{\textit{Test, claim-only training}} \\\hline
Dense & $67.00\pm0.93$ & $95.80\pm0.53$ & $66.05\pm2.81$ & $78.17\pm2.04$ & $+11.17\pm1.92$ \\
Strict SpERT & $65.32\pm2.93$ & $98.53\pm1.63$ & $39.74\pm6.94$ & $56.31\pm6.98$ & $-9.01\pm4.58$ \\
MLP & $57.84\pm1.98$ & $98.15\pm2.68$ & $46.84\pm1.70$ & $63.39\pm1.59$ & $+5.55\pm0.72$ \\
SPN & $61.39\pm1.45$ & $95.14\pm1.24$ & $87.37\pm1.35$ & $91.08\pm1.07$ & $+29.69\pm1.90$ \\
\hline\multicolumn{6}{l}{\textit{Test, mixed training}} \\\hline
Dense & $67.16\pm1.57$ & $95.85\pm0.92$ & $67.11\pm2.91$ & $78.92\pm2.21$ & $+11.76\pm2.80$ \\
Strict SpERT & $62.97\pm2.09$ & $99.01\pm0.92$ & $39.08\pm3.74$ & $55.96\pm3.75$ & $-7.01\pm5.74$ \\
MLP & $59.18\pm1.86$ & $97.07\pm1.76$ & $47.63\pm2.01$ & $63.88\pm1.90$ & $+4.70\pm0.27$ \\
SPN & $60.79\pm2.93$ & $91.64\pm1.71$ & $74.61\pm5.54$ & $82.15\pm3.43$ & $+21.35\pm1.80$ \\
\hline
\end{tabular*}
\caption{Gold-candidate oracle: predicted-only supervision, R@P selection.}
\label{tab:oracle-s2}
\end{table*}

\begin{table*}[!t]
\centering
\footnotesize
\setlength{\tabcolsep}{3pt}
\renewcommand{\arraystretch}{1.12}
\begin{tabular*}{\textwidth}{@{\extracolsep{\fill}}lrrrrr@{}}
\hline
Head & Predicted F1 & Gold P & Gold R & Gold F1 & $\Delta$F1 \\
\hline
\hline\multicolumn{6}{l}{\textit{Validation, claim-only training}} \\\hline
Dense & $72.19\pm1.69$ & $97.60\pm1.09$ & $72.69\pm1.85$ & $83.31\pm1.32$ & $+11.13\pm1.34$ \\
Strict SpERT & $69.44\pm1.80$ & $95.06\pm3.32$ & $43.72\pm7.87$ & $59.48\pm7.07$ & $-9.96\pm8.30$ \\
MLP & $60.33\pm1.47$ & $94.39\pm2.03$ & $57.31\pm2.74$ & $71.26\pm1.75$ & $+10.93\pm2.25$ \\
SPN & $69.55\pm1.49$ & $95.94\pm2.10$ & $88.72\pm3.81$ & $92.12\pm1.48$ & $+22.57\pm2.47$ \\
\hline\multicolumn{6}{l}{\textit{Validation, mixed training}} \\\hline
Dense & $73.06\pm1.45$ & $97.56\pm0.67$ & $71.41\pm4.77$ & $82.39\pm3.15$ & $+9.32\pm3.69$ \\
Strict SpERT & $69.57\pm1.02$ & $93.35\pm1.43$ & $49.87\pm3.37$ & $64.94\pm2.67$ & $-4.63\pm3.10$ \\
MLP & $64.88\pm1.98$ & $89.27\pm3.90$ & $63.46\pm3.71$ & $74.06\pm1.93$ & $+9.18\pm2.23$ \\
SPN & $70.70\pm1.69$ & $93.60\pm0.75$ & $84.23\pm2.34$ & $88.65\pm1.25$ & $+17.95\pm2.30$ \\
\hline\multicolumn{6}{l}{\textit{Test, claim-only training}} \\\hline
Dense & $66.17\pm1.21$ & $95.52\pm0.86$ & $70.13\pm2.11$ & $80.87\pm1.48$ & $+14.70\pm1.47$ \\
Strict SpERT & $64.51\pm1.10$ & $97.89\pm1.97$ & $43.29\pm7.41$ & $59.67\pm6.70$ & $-4.83\pm7.48$ \\
MLP & $58.43\pm2.84$ & $92.07\pm5.17$ & $56.84\pm2.16$ & $70.19\pm1.29$ & $+11.76\pm1.99$ \\
SPN & $60.69\pm1.80$ & $91.90\pm4.08$ & $89.08\pm2.21$ & $90.41\pm2.20$ & $+29.72\pm2.11$ \\
\hline\multicolumn{6}{l}{\textit{Test, mixed training}} \\\hline
Dense & $66.05\pm1.47$ & $95.71\pm1.17$ & $68.29\pm6.42$ & $79.59\pm4.75$ & $+13.54\pm3.51$ \\
Strict SpERT & $62.54\pm2.29$ & $96.96\pm1.49$ & $41.71\pm2.35$ & $58.30\pm2.35$ & $-4.24\pm2.75$ \\
MLP & $61.16\pm2.98$ & $91.59\pm3.04$ & $57.76\pm3.90$ & $70.75\pm2.77$ & $+9.59\pm2.56$ \\
SPN & $62.66\pm1.88$ & $91.93\pm1.78$ & $80.79\pm1.83$ & $85.99\pm1.52$ & $+23.33\pm2.13$ \\
\hline
\end{tabular*}
\caption{Gold-candidate oracle: gold-plus-predicted supervision, maximum-F1 selection.}
\label{tab:oracle-s3}
\end{table*}
\begin{table*}[!t]
\centering
\footnotesize
\setlength{\tabcolsep}{3pt}
\renewcommand{\arraystretch}{1.12}
\begin{tabular*}{\textwidth}{@{\extracolsep{\fill}}lrrrrr@{}}
\hline
Head & Predicted F1 & Gold P & Gold R & Gold F1 & $\Delta$F1 \\
\hline
\hline\multicolumn{6}{l}{\textit{Validation, claim-only training}} \\\hline
Dense & $71.78\pm1.10$ & $96.59\pm1.50$ & $71.92\pm2.70$ & $82.42\pm1.66$ & $+10.64\pm2.32$ \\
Strict SpERT & $70.43\pm1.47$ & $95.88\pm2.23$ & $46.54\pm6.59$ & $62.41\pm6.14$ & $-8.02\pm6.98$ \\
MLP & $61.72\pm2.24$ & $92.02\pm2.14$ & $59.23\pm4.77$ & $71.92\pm3.06$ & $+10.20\pm3.17$ \\
SPN & $69.27\pm1.26$ & $96.09\pm2.34$ & $86.54\pm2.17$ & $91.03\pm0.98$ & $+21.76\pm1.44$ \\
\hline\multicolumn{6}{l}{\textit{Validation, mixed training}} \\\hline
Dense & $72.68\pm1.44$ & $95.63\pm2.04$ & $70.00\pm1.78$ & $80.83\pm1.74$ & $+8.14\pm2.55$ \\
Strict SpERT & $70.06\pm0.93$ & $92.95\pm2.79$ & $52.82\pm2.92$ & $67.28\pm1.83$ & $-2.77\pm2.10$ \\
MLP & $67.67\pm0.94$ & $92.34\pm2.59$ & $63.72\pm2.29$ & $75.34\pm0.88$ & $+7.68\pm0.95$ \\
SPN & $70.65\pm1.59$ & $92.50\pm2.76$ & $83.46\pm4.43$ & $87.64\pm1.73$ & $+16.99\pm0.68$ \\
\hline\multicolumn{6}{l}{\textit{Test, claim-only training}} \\\hline
Dense & $65.46\pm2.43$ & $95.32\pm0.62$ & $69.61\pm4.61$ & $80.39\pm2.96$ & $+14.93\pm4.66$ \\
Strict SpERT & $63.62\pm1.03$ & $98.52\pm0.98$ & $42.76\pm7.40$ & $59.32\pm7.43$ & $-4.30\pm8.25$ \\
MLP & $60.10\pm2.52$ & $91.01\pm3.14$ & $57.37\pm4.98$ & $70.22\pm3.70$ & $+10.12\pm2.78$ \\
SPN & $61.34\pm2.87$ & $92.71\pm3.09$ & $87.50\pm2.51$ & $89.99\pm1.92$ & $+28.65\pm3.58$ \\
\hline\multicolumn{6}{l}{\textit{Test, mixed training}} \\\hline
Dense & $66.36\pm1.80$ & $94.32\pm1.13$ & $65.53\pm4.30$ & $77.27\pm3.04$ & $+10.91\pm3.92$ \\
Strict SpERT & $64.99\pm1.95$ & $97.42\pm1.87$ & $44.34\pm2.85$ & $60.90\pm2.71$ & $-4.09\pm2.98$ \\
MLP & $62.51\pm1.86$ & $92.97\pm0.86$ & $57.37\pm1.83$ & $70.94\pm1.40$ & $+8.43\pm0.90$ \\
SPN & $62.56\pm1.19$ & $89.86\pm2.76$ & $78.68\pm2.31$ & $83.87\pm1.78$ & $+21.31\pm2.60$ \\
\hline
\end{tabular*}
\caption{Gold-candidate oracle: predicted-only supervision, maximum-F1 selection.}
\label{tab:oracle-s4}
\end{table*}

\subsection{SPN candidate competition}
\label{sec:competition-results}
Table~\ref{tab:competition-main} replays mixed-trained R@P SPN models on
validation and test claim passages, with the gate off. Predicted
uses the original span pool. False-candidate removal drops spans that do
not match a gold role and boundary, without adding missing spans. Gold only
supplies all annotated role spans. Grouping is rerun on each pool with the
same checkpoint, threshold, and decoder, so removal can change associations
and recover records even though it adds no spans. These predicted rows
differ from the full mixed-stream results because nonclaims are excluded.

For gold-plus-predicted training, mean test F1 rises from 62.44 to 84.59
after false-candidate removal, compared with 86.17 with gold-only spans. The corresponding
predicted-only values are 60.79, 80.87, and 82.15. Removing false spans
recovers much of the oracle improvement in these SPN settings.
Table~\ref{tab:competition-full} extends the comparison to both training
populations and both selection objectives on validation only. F1 after removal
exceeds predicted F1 in all eight conditions. This controlled evidence for
candidate competition is specific to SPN, and removal requires gold
information unavailable during ordinary inference.
\begin{table*}[!t]
\centering
\footnotesize
\setlength{\tabcolsep}{3pt}
\renewcommand{\arraystretch}{1.12}
\begin{tabular*}{\textwidth}{@{\extracolsep{\fill}}lrrrrrr@{}}
\hline
& \multicolumn{3}{c}{Validation} & \multicolumn{3}{c}{Test} \\\cline{2-4}\cline{5-7}
Inference candidates & P & R & F1 & P & R & F1 \\
\hline
\hline\multicolumn{7}{l}{\textit{Gold-plus-predicted supervision}} \\\hline
Predicted & $78.06\pm0.09$ & $63.85\pm4.50$ & $70.17\pm2.78$ & $70.21\pm1.84$ & $56.32\pm3.37$ & $62.44\pm2.14$ \\
False-candidate removal & $95.54\pm1.70$ & $76.79\pm2.62$ & $85.13\pm2.02$ & $92.81\pm1.25$ & $77.76\pm2.52$ & $84.59\pm1.29$ \\
Gold only & $95.53\pm1.75$ & $82.31\pm2.47$ & $88.42\pm2.04$ & $92.88\pm1.41$ & $80.39\pm2.05$ & $86.17\pm1.17$ \\
\hline\multicolumn{7}{l}{\textit{Predicted-only supervision}} \\\hline
Predicted & $77.91\pm0.08$ & $61.03\pm4.50$ & $68.37\pm2.84$ & $69.74\pm2.76$ & $53.95\pm3.63$ & $60.79\pm2.93$ \\
False-candidate removal & $93.42\pm2.66$ & $74.74\pm5.30$ & $82.91\pm2.85$ & $91.25\pm1.93$ & $72.76\pm5.91$ & $80.87\pm4.01$ \\
Gold only & $93.76\pm2.87$ & $78.72\pm6.32$ & $85.41\pm3.30$ & $91.64\pm1.71$ & $74.61\pm5.54$ & $82.15\pm3.43$ \\
\hline
\end{tabular*}
\caption{SPN false-candidate removal on claim passages, gate off. Gold-only rows match Table~\ref{tab:oracle-main}. Removal requires gold information.}
\label{tab:competition-main}
\end{table*}
\begin{table*}[!t]
\centering
\footnotesize
\setlength{\tabcolsep}{3pt}
\renewcommand{\arraystretch}{1.12}
\begin{tabular*}{\textwidth}{@{\extracolsep{\fill}}llrrr@{}}
\hline
Supervision / selection & Training & Predicted F1 & F1 after removal & Gold-only F1 \\
\hline
gold+pred/R@P & mixed & $70.17\pm2.78$ & $85.13\pm2.02$ & $88.42\pm2.04$ \\
gold+pred/R@P & claim-only & $66.86\pm3.42$ & $83.10\pm4.04$ & $87.85\pm4.08$ \\
pred-only/R@P & mixed & $68.37\pm2.84$ & $82.91\pm2.85$ & $85.41\pm3.30$ \\
pred-only/R@P & claim-only & $68.09\pm1.49$ & $86.58\pm1.10$ & $91.17\pm1.35$ \\
gold+pred/max-F1 & mixed & $70.70\pm1.69$ & $85.33\pm1.15$ & $88.65\pm1.25$ \\
gold+pred/max-F1 & claim-only & $69.55\pm1.49$ & $87.38\pm0.76$ & $92.12\pm1.48$ \\
pred-only/max-F1 & mixed & $70.65\pm1.59$ & $84.49\pm1.07$ & $87.64\pm1.73$ \\
pred-only/max-F1 & claim-only & $69.27\pm1.26$ & $86.52\pm0.84$ & $91.03\pm0.98$ \\
\hline
\end{tabular*}

\caption{Validation SPN false-candidate removal across supervision, selection, and training-population settings.}
\label{tab:competition-full}
\end{table*}

\subsection{Additional baseline diagnostics}
\label{sec:baseline-results}
Tables~\ref{tab:baselines-raw} and~\ref{tab:baselines-presence} rescore the
same saved baseline outputs used for the exact and containment results in
Table~\ref{tab:baselines-main}. They introduce no new model fitting or test
threshold selection. Raw-string scoring compares EAV field strings within
a passage without requiring the particular source-occurrence offsets used
by exact-span scoring. Passage presence tests whether a passage produces
any record against whether it contains a gold record, without checking
whether the emitted fields or associations are correct.

For the policy-guided LLM, raw-string test F1 is 60.95 versus 57.14 under
exact-span scoring, so relaxing occurrence grounding recovers only part of
the extraction errors. The generic LLM reaches 89.80 passage-presence F1
but only 26.83 exact-EAV F1: detecting where to emit records does not ensure
that those records are correct. These metrics evaluate different units and
should not be treated as interchangeable extraction scores.

\begin{table*}[!t]
\centering
\footnotesize
\setlength{\tabcolsep}{3pt}
\renewcommand{\arraystretch}{1.12}
\begin{tabular*}{\textwidth}{@{\extracolsep{\fill}}lrrrrrr@{}}
\hline
& \multicolumn{3}{c}{Validation} & \multicolumn{3}{c}{Test} \\\cline{2-4}\cline{5-7}
Baseline & P & R & F1 & P & R & F1 \\
\hline
GLiNER native 0.50 & $8.47$ & $3.21$ & $4.65$ & $6.90$ & $2.63$ & $3.81$ \\
GLiNER calibrated & $26.32$ & $3.21$ & $5.71$ & $15.38$ & $2.63$ & $4.49$ \\
NuExtract 2.0 2B & $15.27$ & $12.82$ & $13.94$ & $18.12$ & $16.45$ & $17.24$ \\
LLM generic & $22.99$ & $27.56$ & $25.07$ & $26.70$ & $30.92$ & $28.66$ \\
LLM policy-guided & $55.56$ & $51.28$ & $53.33$ & $58.90$ & $63.16$ & $60.95$ \\
\hline
\end{tabular*}

\caption{Raw-string baseline P/R/F1 (\%). Single runs, with GLiNER calibration on validation.}
\label{tab:baselines-raw}
\end{table*}
\begin{table*}[!t]
\centering
\footnotesize
\setlength{\tabcolsep}{3pt}
\renewcommand{\arraystretch}{1.12}
\begin{tabular*}{\textwidth}{@{\extracolsep{\fill}}lrrrrrr@{}}
\hline
& \multicolumn{3}{c}{Validation} & \multicolumn{3}{c}{Test} \\\cline{2-4}\cline{5-7}
Baseline & P & R & F1 & P & R & F1 \\
\hline
GLiNER native 0.50 & $80.00$ & $34.78$ & $48.48$ & $68.18$ & $26.09$ & $37.74$ \\
GLiNER calibrated & $94.44$ & $14.78$ & $25.56$ & $90.91$ & $17.39$ & $29.20$ \\
NuExtract 2.0 2B & $79.55$ & $91.30$ & $85.02$ & $72.60$ & $92.17$ & $81.23$ \\
LLM generic & $89.76$ & $99.13$ & $94.21$ & $84.62$ & $95.65$ & $89.80$ \\
LLM policy-guided & $94.06$ & $82.61$ & $87.96$ & $90.09$ & $86.96$ & $88.50$ \\
\hline
\end{tabular*}

\caption{Passage-presence baseline P/R/F1 (\%). Single runs, with GLiNER calibration on validation.}
\label{tab:baselines-presence}
\end{table*}

%% file: main.bbl
\begin{thebibliography}{38}
\providecommand{\natexlab}[1]{#1}

\bibitem[{Angeli et~al.(2015)Angeli, Premkumar, and Manning}]{angeli2015openie}
Gabor Angeli, Melvin~Johnson Premkumar, and Christopher~D. Manning. 2015.
\newblock \href {https://doi.org/10.3115/v1/P15-1034} {Leveraging linguistic
  structure for open domain information extraction}.
\newblock In \emph{Proceedings of the 53rd Annual Meeting of the Association
  for Computational Linguistics}, pages 344--354.

\bibitem[{Arora et~al.(2023)Arora, Yang, Eyuboglu, Narayan, Hojel, Trummer, and
  R{\'e}}]{arora2023evaporate}
Simran Arora, Brandon Yang, Sabri Eyuboglu, Avanika Narayan, Andrew Hojel,
  Immanuel Trummer, and Christopher R{\'e}. 2023.
\newblock \href {https://doi.org/10.14778/3626292.3626294} {Language models
  enable simple systems for generating structured views of heterogeneous data
  lakes}.
\newblock \emph{Proceedings of the VLDB Endowment}, 17(2):92--105.

\bibitem[{Bell(2025)}]{bell2025less}
Andrew Bell. 2025.
\newblock \href {https://doi.org/10.18653/v1/2025.fever-1.6} {Less can be more:
  An empirical evaluation of small and large language models for sentence-level
  claim detection}.
\newblock In \emph{Proceedings of the Eighth Fact Extraction and VERification
  Workshop (FEVER)}, pages 85--90, Vienna, Austria. Association for
  Computational Linguistics.

\bibitem[{Boylan et~al.(2025)Boylan, Hokamp, and Ghalandari}]{boylan2025glirel}
Jack Boylan, Chris Hokamp, and Demian~Gholipour Ghalandari. 2025.
\newblock \href {https://doi.org/10.18653/v1/2025.naacl-long.418} {{GLiREL} --
  generalist model for zero-shot relation extraction}.
\newblock In \emph{Proceedings of the 2025 Conference of the Nations of the
  Americas Chapter of the Association for Computational Linguistics: Human
  Language Technologies (Volume 1: Long Papers)}, pages 8230--8245,
  Albuquerque, New Mexico. Association for Computational Linguistics.

\bibitem[{Brinkmann et~al.(2024)Brinkmann, Shraga, and
  Bizer}]{brinkmann2024extractgpt}
Alexander Brinkmann, Roee Shraga, and Christian Bizer. 2024.
\newblock \href {https://doi.org/10.1007/978-3-031-78090-5_4} {{ExtractGPT}:
  Exploring the potential of large language models for product attribute value
  extraction}.
\newblock In \emph{Information Integration and Web Intelligence}, Lecture Notes
  in Computer Science, pages 38--52. Springer Nature Switzerland.

\bibitem[{Chia et~al.(2022)Chia, Bing, Aljunied, Si, and
  Poria}]{chia2022hyperred}
Yew~Ken Chia, Lidong Bing, Sharifah~Mahani Aljunied, Luo Si, and Soujanya
  Poria. 2022.
\newblock \href {https://doi.org/10.18653/v1/2022.emnlp-main.688} {A dataset
  for hyper-relational extraction and a cube-filling approach}.
\newblock In \emph{Proceedings of the 2022 Conference on Empirical Methods in
  Natural Language Processing}, pages 10114--10133, Abu Dhabi, United Arab
  Emirates. Association for Computational Linguistics.

\bibitem[{Dozat and Manning(2017)}]{dozat2017biaffine}
Timothy Dozat and Christopher~D. Manning. 2017.
\newblock \href {https://arxiv.org/abs/1611.01734} {Deep biaffine attention for
  neural dependency parsing}.
\newblock In \emph{Proceedings of the 5th International Conference on Learning
  Representations}.

\bibitem[{Eberts and Ulges(2020)}]{eberts2020spert}
Markus Eberts and Adrian Ulges. 2020.
\newblock \href {https://doi.org/10.3233/FAIA200321} {Span-based joint entity
  and relation extraction with transformer pre-training}.
\newblock In \emph{Proceedings of the 24th European Conference on Artificial
  Intelligence}, pages 2006--2013.

\bibitem[{{Fastino}(2026)}]{fastino2026gliner25}
{Fastino}. 2026.
\newblock \href {https://huggingface.co/fastino/gliner2.5-base-v1}
  {{GLiNER2.5}-base-v1}.
\newblock Hugging Face model card.
\newblock Accessed 29 October 2026.

\bibitem[{Harper et~al.(2021)Harper, Cox, Kohler, Scerri, Daniel~Jr., and
  Groth}]{harper2021measeval}
Corey Harper, Jessica Cox, Curt Kohler, Antony Scerri, Ron Daniel~Jr., and Paul
  Groth. 2021.
\newblock \href {https://doi.org/10.18653/v1/2021.semeval-1.38} {{SemEval-2021}
  task 8: {MeasEval}---extracting counts and measurements and their related
  contexts}.
\newblock In \emph{Proceedings of the 15th International Workshop on Semantic
  Evaluation}, pages 306--316.

\bibitem[{Hassan et~al.(2017)Hassan, Arslan, Li, and
  Tremayne}]{hassan2017claimbuster}
Naeemul Hassan, Fatma Arslan, Chengkai Li, and Mark Tremayne. 2017.
\newblock \href {https://doi.org/10.1145/3097983.3098131} {Toward automated
  fact-checking: Detecting check-worthy factual claims by {ClaimBuster}}.
\newblock In \emph{Proceedings of the 23rd ACM SIGKDD International Conference
  on Knowledge Discovery and Data Mining}, pages 1803--1812. Association for
  Computing Machinery.

\bibitem[{Huguet~Cabot and Navigli(2021)}]{huguetcabot2021rebel}
Pere-Llu{\'i}s Huguet~Cabot and Roberto Navigli. 2021.
\newblock \href {https://doi.org/10.18653/v1/2021.findings-emnlp.204} {{REBEL}:
  Relation extraction by end-to-end language generation}.
\newblock In \emph{Findings of the Association for Computational Linguistics:
  {EMNLP} 2021}, pages 2370--2381. Association for Computational Linguistics.

\bibitem[{Kolluru et~al.(2020)Kolluru, Adlakha, Aggarwal, Mausam, and
  Chakrabarti}]{kolluru2020openie6}
Keshav Kolluru, Vaibhav Adlakha, Samarth Aggarwal, Mausam, and Soumen
  Chakrabarti. 2020.
\newblock \href {https://doi.org/10.18653/v1/2020.emnlp-main.306} {{OpenIE6}:
  Iterative grid labeling and coordination analysis for open information
  extraction}.
\newblock In \emph{Proceedings of the 2020 Conference on Empirical Methods in
  Natural Language Processing (EMNLP)}, pages 3748--3761, Online. Association
  for Computational Linguistics.

\bibitem[{Lu et~al.(2022)Lu, Liu, Dai, Xiao, Lin, Han, Sun, and Wu}]{lu2022uie}
Yaojie Lu, Qing Liu, Dai Dai, Xinyan Xiao, Hongyu Lin, Xianpei Han, Le~Sun, and
  Hua Wu. 2022.
\newblock \href {https://doi.org/10.18653/v1/2022.acl-long.395} {Unified
  structure generation for universal information extraction}.
\newblock In \emph{Proceedings of the 60th Annual Meeting of the Association
  for Computational Linguistics (Volume 1: Long Papers)}, pages 5755--5772.
  Association for Computational Linguistics.

\bibitem[{Metropolitansky and Larson(2025)}]{metropolitansky2025claimify}
Dasha Metropolitansky and Jonathan Larson. 2025.
\newblock \href {https://doi.org/10.18653/v1/2025.acl-long.348} {Towards
  effective extraction and evaluation of factual claims}.
\newblock In \emph{Proceedings of the 63rd Annual Meeting of the Association
  for Computational Linguistics (Volume 1: Long Papers)}, pages 6996--7045,
  Vienna, Austria. Association for Computational Linguistics.

\bibitem[{{NuMind}(2025)}]{numind2025nuextract}
{NuMind}. 2025.
\newblock \href {https://huggingface.co/numind/NuExtract-2.0-2B} {{NuExtract}
  2.0 2b}.
\newblock Hugging Face model card.
\newblock Accessed 29 October 2026.

\bibitem[{Ping et~al.(2023)Ping, Lu, Gan, Wang, Zhang, Zhang, and
  Zhang}]{ping2023uniex}
Yang Ping, JunYu Lu, Ruyi Gan, Junjie Wang, Yuxiang Zhang, Pingjian Zhang, and
  Jiaxing Zhang. 2023.
\newblock \href {https://doi.org/10.18653/v1/2023.acl-long.907} {{UniEX}: An
  effective and efficient framework for unified information extraction via a
  span-extractive perspective}.
\newblock In \emph{Proceedings of the 61st Annual Meeting of the Association
  for Computational Linguistics (Volume 1: Long Papers)}, pages 16424--16440.
  Association for Computational Linguistics.

\bibitem[{Potta et~al.(2024)Potta, Asthana, Yadav, Goyal, Patnaik, and
  Jain}]{potta2024attrisage}
Rohan Potta, Mallika Asthana, Siddhant Yadav, Nidhi Goyal, Sai Patnaik, and
  Parul Jain. 2024.
\newblock \href {https://doi.org/10.18653/v1/2024.eacl-srw.8} {{AttriSage}:
  Product attribute value extraction using graph neural networks}.
\newblock In \emph{Proceedings of the 18th Conference of the European Chapter
  of the Association for Computational Linguistics: Student Research Workshop},
  pages 89--94. Association for Computational Linguistics.

\bibitem[{Stanovsky et~al.(2018)Stanovsky, Michael, Zettlemoyer, and
  Dagan}]{stanovsky2018supervised}
Gabriel Stanovsky, Julian Michael, Luke Zettlemoyer, and Ido Dagan. 2018.
\newblock \href {https://doi.org/10.18653/v1/N18-1081} {Supervised open
  information extraction}.
\newblock In \emph{Proceedings of the 2018 Conference of the North American
  Chapter of the Association for Computational Linguistics}, pages 885--895.

\bibitem[{Stepanov et~al.(2026)Stepanov, Lukashov, Shtopko, and
  Kalyanarangan}]{stepanov2026glinerrelex}
Ihor Stepanov, Oleksandr Lukashov, Mykhailo Shtopko, and Vivek Kalyanarangan.
  2026.
\newblock \href {https://doi.org/10.48550/arXiv.2605.10108} {{GLiNER-Relex}: A
  unified framework for joint named entity recognition and relation
  extraction}.
\newblock \emph{arXiv preprint arXiv:2605.10108}.

\bibitem[{Sui et~al.(2024)Sui, Zeng, Chen, Liu, and Zhao}]{sui2024spn}
Dianbo Sui, Xiangrong Zeng, Yubo Chen, Kang Liu, and Jun Zhao. 2024.
\newblock \href {https://doi.org/10.1109/TNNLS.2023.3264735} {Joint entity and
  relation extraction with set prediction networks}.
\newblock \emph{IEEE Transactions on Neural Networks and Learning Systems},
  35(9):12784--12795.

\bibitem[{Vasilkovsky et~al.(2022)Vasilkovsky, Alekseev, Malykh, Shenbin,
  Tutubalina, Salikhov, Stepnov, Chertok, and Nikolenko}]{vasilkovsky2022detie}
Michael Vasilkovsky, Anton Alekseev, Valentin Malykh, Ilya Shenbin, Elena
  Tutubalina, Dmitriy Salikhov, Mikhail Stepnov, Andrey Chertok, and Sergey
  Nikolenko. 2022.
\newblock \href {https://doi.org/10.1609/aaai.v36i10.21393} {{DetIE}:
  Multilingual open information extraction inspired by object detection}.
\newblock In \emph{Proceedings of the AAAI Conference on Artificial
  Intelligence}, volume~36, pages 11412--11420.

\bibitem[{Wang et~al.(2020)Wang, Yu, Zhang, Liu, Zhu, and
  Sun}]{wang2020tplinker}
Yucheng Wang, Bowen Yu, Yueyang Zhang, Tingwen Liu, Hongsong Zhu, and Limin
  Sun. 2020.
\newblock \href {https://doi.org/10.18653/v1/2020.coling-main.138} {{TPLinker}:
  Single-stage joint extraction of entities and relations through token pair
  linking}.
\newblock In \emph{Proceedings of the 28th International Conference on
  Computational Linguistics}, pages 1572--1582. International Committee on
  Computational Linguistics.

\bibitem[{Warner et~al.(2025)Warner, Chaffin, Clavi{\'e}, Weller,
  Hallstr{\"o}m, Taghadouini, Gallagher, Biswas, Ladhak, Aarsen, Adams, Howard,
  and Poli}]{warner2025modernbert}
Benjamin Warner, Antoine Chaffin, Benjamin Clavi{\'e}, Orion Weller, Oskar
  Hallstr{\"o}m, Said Taghadouini, Alexis Gallagher, Raja Biswas, Faisal
  Ladhak, Tom Aarsen, Griffin~Thomas Adams, Jeremy Howard, and Iacopo Poli.
  2025.
\newblock \href {https://doi.org/10.18653/v1/2025.acl-long.127} {Smarter,
  better, faster, longer: A modern bidirectional encoder for fast, memory
  efficient, and long context finetuning and inference}.
\newblock In \emph{Proceedings of the 63rd Annual Meeting of the Association
  for Computational Linguistics (Volume 1: Long Papers)}, pages 2526--2547.

\bibitem[{Wei et~al.(2020)Wei, Su, Wang, Tian, and Chang}]{wei2020casrel}
Zhepei Wei, Jianlin Su, Yue Wang, Yuan Tian, and Yi~Chang. 2020.
\newblock \href {https://doi.org/10.18653/v1/2020.acl-main.136} {A novel
  cascade binary tagging framework for relational triple extraction}.
\newblock In \emph{Proceedings of the 58th Annual Meeting of the Association
  for Computational Linguistics}, pages 1476--1488. Association for
  Computational Linguistics.

\bibitem[{Wu et~al.(2022)Wu, Zhang, and Li}]{wu2022texttotable}
Xueqing Wu, Jiacheng Zhang, and Hang Li. 2022.
\newblock \href {https://doi.org/10.18653/v1/2022.acl-long.180}
  {{Text-to-Table}: A new way of information extraction}.
\newblock In \emph{Proceedings of the 60th Annual Meeting of the Association
  for Computational Linguistics (Volume 1: Long Papers)}, pages 2518--2533,
  Dublin, Ireland. Association for Computational Linguistics.

\bibitem[{Xu et~al.(2019)Xu, Wang, Mao, Jiang, and Lan}]{xu2019scaling}
Huimin Xu, Wenting Wang, Xin Mao, Xinyu Jiang, and Man Lan. 2019.
\newblock \href {https://doi.org/10.18653/v1/P19-1514} {Scaling up open tagging
  from tens to thousands: Comprehension empowered attribute value extraction
  from product title}.
\newblock In \emph{Proceedings of the 57th Annual Meeting of the Association
  for Computational Linguistics}, pages 5214--5223.

\bibitem[{Xu et~al.(2026)Xu, Xiao, Barry, Elkaref, Zou, Jiang, Zhang, Giammona,
  De~Mel, and Han}]{xu2026zoes}
Xueqiang Xu, Jinfeng Xiao, James Barry, Mohab Elkaref, Jiaru Zou, Pengcheng
  Jiang, Yunyi Zhang, Maxwell~J Giammona, Geeth De~Mel, and Jiawei Han. 2026.
\newblock \href {https://doi.org/10.18653/v1/2026.eacl-long.354} {Zero-shot
  open-schema entity structure discovery}.
\newblock In \emph{Proceedings of the 19th Conference of the European Chapter
  of the Association for Computational Linguistics (Volume 1: Long Papers)},
  pages 7547--7561. Association for Computational Linguistics.

\bibitem[{Yahya et~al.(2014)Yahya, Whang, Gupta, and Halevy}]{yahya2014renoun}
Mohamed Yahya, Steven~Euijong Whang, Rahul Gupta, and Alon Halevy. 2014.
\newblock \href {https://doi.org/10.3115/v1/D14-1038} {{ReNoun}: Fact
  extraction for nominal attributes}.
\newblock In \emph{Proceedings of the 2014 Conference on Empirical Methods in
  Natural Language Processing ({EMNLP})}, pages 325--335. Association for
  Computational Linguistics.

\bibitem[{Yang et~al.(2022)Yang, Wang, Yu, Kulkarni, Sanghai, Shu, Elsas, and
  Kanagal}]{yang2022mave}
Li~Yang, Qifan Wang, Zac Yu, Anand Kulkarni, Sumit Sanghai, Bin Shu, Jon Elsas,
  and Bhargav Kanagal. 2022.
\newblock \href {https://doi.org/10.1145/3488560.3498377} {{MAVE}: A product
  dataset for multi-source attribute value extraction}.
\newblock In \emph{Proceedings of the 15th ACM International Conference on Web
  Search and Data Mining}, pages 1256--1265. Association for Computing
  Machinery.

\bibitem[{Ye et~al.(2022)Ye, Lin, Li, and Sun}]{ye2022plmarker}
Deming Ye, Yankai Lin, Peng Li, and Maosong Sun. 2022.
\newblock \href {https://doi.org/10.18653/v1/2022.acl-long.337} {Packed
  levitated marker for entity and relation extraction}.
\newblock In \emph{Proceedings of the 60th Annual Meeting of the Association
  for Computational Linguistics (Volume 1: Long Papers)}, pages 4904--4917.

\bibitem[{Zaratiana et~al.(2025)Zaratiana, Pasternak, Boyd, Hurn-Maloney, and
  Lewis}]{zaratiana2025gliner2}
Urchade Zaratiana, Gil Pasternak, Oliver Boyd, George Hurn-Maloney, and Ash
  Lewis. 2025.
\newblock \href {https://doi.org/10.18653/v1/2025.emnlp-demos.10} {{GLiNER2}:
  Schema-driven multi-task learning for structured information extraction}.
\newblock In \emph{Proceedings of the 2025 Conference on Empirical Methods in
  Natural Language Processing: System Demonstrations}, pages 130--140.

\bibitem[{Zaratiana et~al.(2024)Zaratiana, Tomeh, Holat, and
  Charnois}]{zaratiana2024gliner}
Urchade Zaratiana, Nadi Tomeh, Pierre Holat, and Thierry Charnois. 2024.
\newblock \href {https://doi.org/10.18653/v1/2024.naacl-long.300} {{GLiNER}:
  Generalist model for named entity recognition using bidirectional
  transformer}.
\newblock In \emph{Proceedings of the 2024 Conference of the North American
  Chapter of the Association for Computational Linguistics: Human Language
  Technologies (Volume 1: Long Papers)}, pages 5364--5376.

\bibitem[{Zhang and Zhi(2026)}]{zhang2026miligner}
Jiaqi Zhang and Ruicong Zhi. 2026.
\newblock \href {https://doi.org/10.1049/ccs2.70004} {The research on
  military-retrieval-augmented generation question answering system based on
  {MiliGNER}}.
\newblock \emph{Cognitive Computation and Systems}, 8(1):e70004.

\bibitem[{Zhang et~al.(2021)Zhang, Li, Zhang, and Li}]{zhang2021soae}
Li~Zhang, Yanzeng Li, Ruoyu Zhang, and Wenjie Li. 2021.
\newblock \href {https://proceedings.mlr.press/v157/zhang21f.html} {Semi-open
  attribute extraction from chinese functional description text}.
\newblock In \emph{Proceedings of the 13th Asian Conference on Machine
  Learning}, volume 157 of \emph{Proceedings of Machine Learning Research},
  pages 1505--1520. PMLR.

\bibitem[{Zhang et~al.(2022)Zhang, Zhang, Li, Dong, Shang, Faloutsos, and
  Han}]{zhang2022oamine}
Xinyang Zhang, Chenwei Zhang, Xian Li, Xin~Luna Dong, Jingbo Shang, Christos
  Faloutsos, and Jiawei Han. 2022.
\newblock \href {https://doi.org/10.1145/3485447.3512035} {{OA-Mine}:
  Open-world attribute mining for e-commerce products with weak supervision}.
\newblock In \emph{Proceedings of the ACM Web Conference 2022}, pages
  3153--3161. Association for Computing Machinery.

\bibitem[{Zheng et~al.(2018)Zheng, Mukherjee, Dong, and Li}]{zheng2018opentag}
Guineng Zheng, Subhabrata Mukherjee, Xin~Luna Dong, and Feifei Li. 2018.
\newblock \href {https://doi.org/10.1145/3219819.3219839} {{OpenTag}: Open
  attribute value extraction from product profiles}.
\newblock In \emph{Proceedings of the 24th ACM SIGKDD International Conference
  on Knowledge Discovery and Data Mining}, pages 1049--1058.

\bibitem[{Zhong and Chen(2021)}]{zhong2021pure}
Zexuan Zhong and Danqi Chen. 2021.
\newblock \href {https://doi.org/10.18653/v1/2021.naacl-main.5} {A
  frustratingly easy approach for entity and relation extraction}.
\newblock In \emph{Proceedings of the 2021 Conference of the North American
  Chapter of the Association for Computational Linguistics: Human Language
  Technologies}, pages 50--61.

\end{thebibliography}
